\documentclass[10pt]{article}

\usepackage[utf8]{inputenc}
\usepackage{amsmath,amssymb,amsfonts}
\usepackage{graphicx}
\usepackage{booktabs}
\usepackage{subcaption}
\usepackage{placeins}
\usepackage{multirow}
\usepackage{algorithm}
\usepackage{algorithmic}
\usepackage[mode=image|tex]{standalone}
\usepackage[dvipsnames]{xcolor}
\usepackage{xurl}
\usepackage{hyperref}

\usepackage{amdstyle}
\renewcommand{\paragraph}[1]{\par\noindent\textbf{#1}\enspace\ignorespaces}
\usepackage{tikz}
\usetikzlibrary{arrows.meta,positioning,calc,decorations.pathreplacing,fit,backgrounds}
\definecolor{bfill}{HTML}{DAE8FC}\definecolor{bline}{HTML}{6C8EBF}
\definecolor{ofill}{HTML}{FFE6CC}\definecolor{oline}{HTML}{D79B00}
\definecolor{gline}{HTML}{9AA3AD}\definecolor{ink}{HTML}{2B2F36}

\newcommand{\mxpand}{MXpand}
\newcommand{\mxpandfull}{MXpand(4,6)}

\newcommand{\papertitle}{Extracting a Bit More from Microscaling Formats}
\newcommand{\paperauthors}{%
  Ian Colbert\textsuperscript{1}, Ryan Swann\textsuperscript{1}, Vage Egiazarian\textsuperscript{2}, Erik Schultheis\textsuperscript{2},\\
  Alireza Khodamoradi\textsuperscript{1}, Nicholas J. Fraser\textsuperscript{1}, Dan Alistarh\textsuperscript{2}\\[0.5em]
  \textsuperscript{1}AMD\quad\textsuperscript{2}ISTA
}

\begin{document}

\amdsetrunningtitle{\papertitle}
\twocolumn[\begin{@twocolumnfalse}
\amdmaketitle{\papertitle}{\paperauthors}

\begin{abstract}
LLM serving can benefit from low-precision data formats that reduce memory requirements and accelerate computation, but reducing precision can degrade model quality.
To maintain model quality while capturing these storage and computation benefits, we introduce \mxpandfull{}, a weight format that expands the choice of codewords while preserving compact storage and native low-precision execution.
The design capitalizes on two opportunities: the shared scales of weight groups in pre-trained large language models (LLMs) use only part of the numerical range supported by the E8M0 microscale format, and the AMD Instinct\texttrademark{} MI355X GPU offers the same peak throughput for MXFP4 and MXFP6 arithmetic.
\mxpand{} uses an available scale bit to select between $4$-bit codebooks drawn from the native FP6 lattice, preserving the $4.25$ bits-per-value (BPV) of MXFP4.
The $4$-bit indices are unpacked into MXFP6 operands and executed using native low-precision arithmetic.
We construct codebooks through lattice-constrained search and evaluate groupwise codebook and scale selection with different offline quantization procedures, including GPTQ.
We explore two unpacking strategies: tile-local expansion unpacks weight tiles as they are consumed, and decode-once expansion unpacks $4$-bit codewords into native MXFP6 operands once for reuse across the matrix multiplication.
In serving experiments on AMD Instinct\texttrademark{} MI355X GPUs, \mxpand{} enables single-GPU execution of Llama 3.1 405B and delivers $1.74\times$ the output throughput per GPU of an existing optimized two-GPU FP8 reference at concurrency one.
Furthermore, microbenchmarks that include weight decoding achieve $1.05$--$1.41\times$ speedup over MXFP8 in prefill and $1.29$--$1.96\times$ in decode across the evaluated Llama 3.1 405B projection shapes.
Finally, across six Llama3 and Qwen3 models quantized with GPTQ, \mxpand{} raises mean BF16 accuracy recovery from $97.6\%$ to $98.2\%$ relative to MXFP4 weights at the same weight footprint and FP6 activation precision.
These results establish a practical trade-off between model quality, model residency, and serving efficiency.
\end{abstract}

\end{@twocolumnfalse}]

\section{Introduction}
\label{sec:intro}

Frontier large language models (LLMs) have grown to hundreds of billions and even trillions of parameters.
At this scale, weight volume is a major deployment cost: it affects the number of accelerators needed to hold a model and the amount of data transferred over the network during inference.
Production LLM serving benefits from both compact weight storage and efficient arithmetic, particularly as request batching increases weight reuse~\cite{zhao2024atom}.
Efficient serving therefore calls for compact weight representations that preserve model quality and support native arithmetic.

Reducing the bit width of a data format can degrade model quality.
In our experiments, standard microscaling (MX) formats~\cite{mxspec,rouhani2023microscaling} illustrate this: across six models, MXFP4 weights with MXFP6 activations (W4A6) recover on average $96.1\%$ of BF16 accuracy (Table~\ref{tab:all-methods-rtn}) under round-to-nearest (RTN).
Increasing weight precision to MXFP6 (W6A6) raises average recovery to $99.5\%$, but increases weight storage from $4.25$ to $6.25$ bits per value (BPV).
Expanding the choice of representable values therefore offers an opportunity to extract more from low-bit formats.

Existing methods aim to preserve model quality at low bit widths through different compromises in storage and execution.
One approach uses representations whose values are not supported by native low-precision arithmetic: implementations either expand the weights to BF16 or FP16 before multiplication~\cite{frantar2025marlin,xia2024fp6llm,colbert2026signed}, or require custom accelerators to execute the representation~\cite{guo2022ant,guo2023olive,chen2025bitmod,ramachandran2025microscopiq,mo2025luttensorcore}.
Another approach reclaims bits within existing element encodings, such as repurposing the largest element's exponent field for additional mantissa bits~\cite{lee2025mxplus} or varying the exponent--mantissa allocation across blocks~\cite{kim2026mxffp}.
Alternatively, multi-grid formats use spare scale bits to select among quantization grids for each group~\cite{cook2026adaptive,egiazarian2026grid}.
The selected values are not necessarily supported by native low-precision arithmetic, so implementations require custom arithmetic units~\cite{cook2026adaptive} or restrict their grids to families that existing accelerators can execute~\cite{egiazarian2026grid}.
These methods motivate designing weight storage and arithmetic together.

\begin{figure}[!t]
  \centering
  \includegraphics[width=0.85\columnwidth]{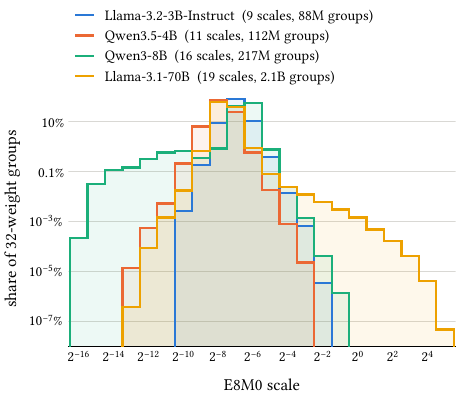}
  \caption{Distribution of E8M0 scales per group of $32$ weights across four models after grid search.}
  \label{fig:scale_distribution}
\end{figure}

To this end, we build on two observations about MX formats and current hardware.
\textbf{Observation 1: MX scale metadata can support additional value selection during inference.}
While the E8M0 shared scale supports a broad dynamic range, we observe a narrower range in the weight scales selected across four LLMs (Figure~\ref{fig:scale_distribution}).
We build on this available capacity to encode a scale and a codebook selector within the same byte, without increasing BPV.
\textbf{Observation 2: The AMD Instinct\texttrademark{} MI355X GPU offers the same peak throughput for MXFP4 and MXFP6 arithmetic~\cite{amd2024cdna4whitepaper}.}
The larger FP6 lattice therefore provides additional codewords with the same peak throughput as FP4.
Together, these observations enable a joint design that combines compact weight storage with richer codeword selection and native low-precision arithmetic.

We introduce \mxpandfull{}, a weight format that implements this design.
Each weight is a 4-bit index into one of several 16-value codebooks drawn from the FP6 lattice. 
Each group of 32 weights shares one metadata byte containing a power-of-two scale and a codebook selector (Figure~\ref{fig:grid-games}).
The selector reuses part of the scale encoding, retaining the $4.25$ BPV footprint of MXFP4 while making every decoded weight a native MXFP6 operand.

Recent work showed that selecting between two grids improves accuracy for INT4 and FP4 grids~\citep{cook2026adaptive} or learned grid pairs~\cite{egiazarian2026grid}.
Realizing this design on existing hardware presents two core challenges.
First, codebooks must preserve model quality while restricting their values to the FP6 lattice, making codebook selection and groupwise scaling central to the quality trade-off.
Second, execution must unpack 4-bit indices into native MXFP6 operands efficiently.
The expansion strategy determines where weights are converted and how often, how much decoded data is reused, and how much memory is required during inference.

To select codebooks, we apply lattice-constrained grid search (LGS) to alternate between assigning weight groups to codebooks and optimizing each codebook over FP6 candidates using dynamic programming.
We evaluate the impact of various codebook selection strategies on model accuracy as well as their composition with existing post-training quantization (PTQ) methods, including groupwise grid assignment interleaved with error correction methods such as GPTQ~\cite{frantar2022gptq}.
To unpack the resulting $4$-bit codes efficiently, \mxpand{} supports two strategies: (1) tile-local, which unpacks tiles of weight indices just in time as they are consumed; and (2) decode-once, which prepares a transient MXFP6 operand for reuse across the matrix multiplication.
We evaluate both strategies across workload sizes to identify where each is preferable, and quantify the resulting execution and memory costs.

\begin{figure*}[t!]
    \centering
    \includegraphics[width=\linewidth]{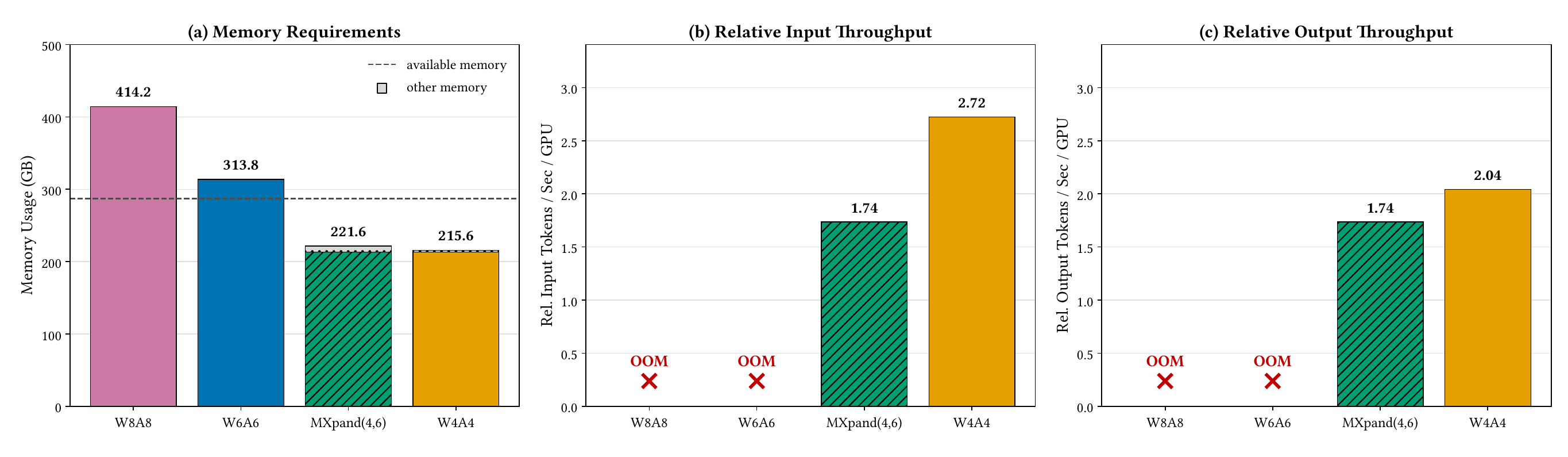}
    \caption{Llama 3.1 405B on one AMD Instinct\texttrademark{} MI355X GPU.
    (a) Peak resident memory, including allocated transient workspace: packed linear weights (colored) plus other allocations.
    The dashed line marks GPU capacity; MXFP8 and MXFP6 exceed it.
    (b) Prefill and (c) decode throughput per GPU for $1024$ input and $1024$ output tokens at concurrency $C=1$, normalized to stock FP8 on two GPUs (see Section~\ref{sec:experiments}).
    Rates are derived from mean TTFT and mean ITL, respectively.
    \mxpand{} and MXFP4 run the whole model on one GPU.}
    \label{fig:405b_single_gpu_model_analysis}
\end{figure*}

We evaluate \mxpand{} through end-to-end serving and kernel microbenchmarks on AMD Instinct\texttrademark{} MI355X GPUs, followed by model accuracy experiments conducted across six Llama3 and Qwen3 models.
\mxpand{} enables single-GPU serving of Llama 3.1 405B (Figure~\ref{fig:405b_single_gpu_model_analysis}): where MXFP8 and MXFP6 weights exceed single-GPU memory capacity, \mxpandfull{} delivers $1.74\times$ the output throughput per GPU of an existing optimized FP8 deployment with two-way tensor parallelism.
Including weight decoding, \mxpand{} kernels achieve up to $1.41\times$ speedup over MXFP8 across prefill microbenchmarks and up to $1.96\times$ across decode microbenchmarks.
Across six Llama3 and Qwen3 models quantized with GPTQ, LGS codebooks raise mean BF16 accuracy recovery from $97.6\%$ to $98.2\%$ relative to MXFP4 weights at the same weight storage and FP6 activation precision (Table~\ref{tab:all-methods-gptq}).

Our contributions are four-fold:
\textbf{First,} we identify how under-utilized scale encodings and rate-matched FP4 and FP6 arithmetic enable richer codeword selection at compact storage (Section~\ref{sec:method}).
\textbf{Second,} we introduce \mxpandfull{}, a $4.25$ BPV weight format with FP6-lattice codebooks, and apply lattice-constrained codebook search and groupwise selection (Section~\ref{sec:method}).
\textbf{Third,} we implement tile-local and decode-once expansion for the AMD Instinct\texttrademark{} MI355X GPU and analyze their conversion, reuse, and memory costs (Section~\ref{sec:kernel}).
\textbf{Fourth,} we evaluate end-to-end serving, kernel performance, and model quality, demonstrating single-GPU deployment of Llama 3.1 70B and 405B (Section~\ref{sec:experiments}).

\section{Background and Related Work}
\label{sec:background}

Block-scaled formats share one scale across a group of low-precision elements.
The microscaling (MX) format, standardized by the Open Compute Project (OCP)~\cite{mxspec}, groups $32$ elements under an $8$-bit power-of-two scale (E8M0).
MX element types include FP8 (E4M3 and E5M2), FP6 (E2M3 and E3M2), and FP4 (E2M1).
MXFP4 and MXFP6 occupy $4.25$ and $6.25$ bits per value (BPV), respectively.
When restricting operands to narrower formats, the cost
of additions begins to dominate that of multiplications~\cite{colbert2025accumulatoraware}.
On the AMD Instinct\texttrademark{} MI355X GPU, the matrix cores of the AMD CDNA\texttrademark{} 4 Architecture execute MXFP4 and MXFP6 at the same peak rate, and the GPU carries $288$\,GB of HBM3E~\cite{amd2024cdna4whitepaper}.
Together with the observation that weight scales can under-utilize the E8M0 exponent range (Figure~\ref{fig:scale_distribution}), rate-matched MXFP4 and MXFP6 arithmetic offers an opportunity to combine compact weight storage with richer representable values.
To this end, \mxpandfull{} uses the available scale encoding capacity to select between $4$-bit codebooks that are subsets of the FP6 lattice, preserving the $4.25$ BPV of MXFP4 while executing with native MXFP6 arithmetic.
We review related work on low-bit formats and their efficient implementation.

\paragraph{Making better use of block-scaled formats.}
Several recent works repurpose encoding capacity inside block-scaled formats. MX+~\cite{lee2025mxplus} observes that the largest element of a block does not need its exponent field and repurposes it as additional mantissa bits, albeit at the cost of additional metadata. MXFFP~\cite{kim2026mxffp} assigns exponent and mantissa bits flexibly at the block and sub-block level. Four Over Six~\cite{cook2025fouroversix} scales some NVFP4 blocks to smaller FP4 values to reduce the error on near-maximal values. IF4~\cite{cook2026adaptive} uses the unused sign bit of the NVFP4 scale to choose between FP4 and INT4 for each group of 16 values, and its authors design a new multiply-accumulate unit to execute it. Grid Games~\cite{egiazarian2026grid} formalizes the choice among two or more 4-bit grids marked by scale bits (PO2 grids), including a family that matrix cores can implement (SFP4), which pairs NVFP4 with two shifted variants. Other work targets the arithmetic of low-bit block floating point~\cite{lo2023bucketgetter} or introduces a dynamic logarithmic format with a matching systolic array~\cite{haghi2024lns}. \mxpand{} shares the goal of reclaiming idle encoding capacity, but it spends the reclaimed scale bits on selecting among codebooks drawn from the FP6 lattice. Every decoded value is therefore a standard element that existing MXFP6 matrix units execute.

\paragraph{Adaptive data types and outlier-aware accelerators.}
A large body of architecture work co-designs custom data types with new processing elements. ANT~\cite{guo2022ant} introduces a fixed-length adaptive numerical type that exploits intra- and inter-tensor distribution differences, and M-ANT~\cite{hu2025mant} extends type adaptation to small groups. BitMoD~\cite{chen2025bitmod} replaces the redundant zero of low-bit FP types with per-group special values and executes the resulting mixture of types on bit-serial processing elements. Outlier-aware designs treat the few large values separately. OLAccel~\cite{park2018olaccel} and GOBO~\cite{zadeh2020gobo} keep outliers at higher precision. OliVe~\cite{guo2023olive} pairs each outlier with a pruned neighbor to keep memory accesses aligned. MicroScopiQ~\cite{ramachandran2025microscopiq} redistributes outlier bits into pruned locations within MX groups. Tender~\cite{lee2024tender} decomposes tensors so that their scale factors are powers of two apart, and Amove~\cite{xie2025amove} introduces a grouped vectorized data type for both weight-only and weight-activation quantization. Other designs vary precision across feature-map regions~\cite{song2020drq} or build bit-flexible datapaths~\cite{judd2016stripes,albericio2017pragmatic,sharma2018bitfusion}. Recent LLM accelerators add bit-width-scalable GEMM units~\cite{chen2026unicore}, hybrid numerical formats in processing-in-memory~\cite{chen2026p3llm}, variable-length activation formats~\cite{fang2025anda}, and hardware for combining rotation with fine-grained group quantization~\cite{kim2026gyrot}. These designs demonstrate the value of data-adaptive representations for preserving model quality at low bit widths, but their reliance on custom accelerators limits deployment on existing hardware.
\mxpand{} brings data-adaptive representations to existing accelerators by restricting codebooks to values supported by native low-precision arithmetic.

\paragraph{Codebooks and lookup tables.}
Representing weights as short indices into a table of values goes back to EIE~\cite{han2016eie}, which executes weight-shared networks~\cite{han2016deepcompression} by decoding weight indices through a lookup table, and to Mokey~\cite{zadeh2022mokey}, which quantizes transformer values to 4-bit indices into dictionaries of fixed-point centroids. For LLMs, non-uniform and codebook quantizers reach high accuracy at $4$ bits or fewer. Examples include NF4~\cite{dettmers2023qlora}, SqueezeLLM~\cite{kim2024squeezellm}, weight clustering~\cite{cho2025edkm}, and vector quantizers~\cite{tseng2024quipsharp,egiazarian2024aqlm}. Dedicated kernels and accelerators make their lookups efficient~\cite{liu2025vqllm,duan2026eva,li2025lutdla}. A complementary line of work uses lookup tables to replace multiplications. LUT Tensor Core~\cite{mo2025luttensorcore}, FIGLUT~\cite{park2025figlut}, OASIS~\cite{wu2026oasis}, and Omni-LUT~\cite{tsai2026omnilut} precompute products of low-bit operands. In these designs, a lookup yields high-precision values or values outside any native low-precision lattice, so it must feed BF16 or FP16 arithmetic or new hardware. The 16-entry codebooks of \mxpand{} are subsets of the FP6 lattice, so a lookup yields a native MXFP6 operand.

\paragraph{Low-bit weights on commodity hardware.}
On existing GPUs, weight-only kernels such as Marlin~\cite{frantar2025marlin} and FP6-LLM~\cite{xia2024fp6llm}, among others~\cite{lin2024awq,colbert2026signed,llama_cpp}, store low-bit weights and dequantize them to FP16 inside the GEMM. QServe~\cite{lin2025qserve} and Atom~\cite{zhao2024atom} pair low-bit weights with low-bit activations on integer matrix cores. Dequantization can erase the benefit of compression on GPUs without native low-bit support~\cite{khan2026dequant}. Architecture work therefore proposes FP-INT GEMM units~\cite{jang2024figna,zou2025axcore} and near-core decompression engines~\cite{gerogiannis2025deca}, and Ecco~\cite{cheng2025ecco} compresses LLM data in the cache hierarchy with non-uniform quantization and Huffman coding, decoded by a parallel pipeline. Similar storage-versus-decoding trade-offs arise for KV caches~\cite{kim2025oaken,du2026bitdecoding}, for joint weight and KV compression~\cite{hong2026singularbit}, and for low-bit floating point in near-data processing~\cite{xie2026ndpfp}. \mxpand{} differs from these systems in the representation it supplies to native arithmetic.
It expands compact $4$-bit weight codes into MXFP6 operands rather than FP16 values, retaining low-precision matrix execution (Section~\ref{sec:kernel}).

\paragraph{Quantization algorithms.}
For each group of weights, the power-of-two scale and the codebook together define the quantization grid.
\mxpand{} defines the weight storage format and its execution, while lattice-constrained grid search (LGS) determines the grids.
Offline post-training quantization (PTQ) algorithms then map weight values to one of these grids and compensate for the resulting error.
LGS constructs the codebooks before quantizing a layer; groupwise grid assignment is then interleaved with GPTQ~\cite{frantar2022gptq}, which greedily compensates for rounding errors by updating weights using second-order information.
We also study blockwise Hadamard rotations following MR-GPTQ~\cite{egiazarian2026bridging}.
Alternative error correction and rotation methods provide complementary choices: Qronos~\cite{zhang2026qronos} additionally accounts for quantization error propagated from activation quantization and/or from previously quantized layers, while MR-Qronos~\cite{sanjeet2026pushing} combines this with block rotations, similar to MR-GPTQ.
PiSO~\cite{amboage2026optimal} interleaves grid optimization with GPTQ or Qronos at layer or group boundaries, refining a real-valued scale over a fixed uniform codebook; in contrast, LGS jointly searches for the scale and the codebook under the constraint of native MXFP6 arithmetic (Section~\ref{sec:method}).
QuaRot~\cite{ashkboos2024quarot} uses full-vector Hadamard rotations to redistribute outliers, whereas SpinQuant~\cite{liu2025spinquant} learns rotations to further improve accuracy.
Our focus is on \mxpand{}'s representation and execution; these alternatives, among others, are not evaluated in this work.

\section{Quantizing to Multiple Grids}
\label{sec:method}
\mxpandfull{} represents each weight as a $4$-bit index into an FP6-lattice codebook.
Each group of $32$ weights shares a metadata byte containing a power-of-two scale and a codebook selector, which together define the quantization grid.
Each $4$-bit index selects a value from this grid.
We describe the representation, codebook construction, and groupwise quantization below.

\begin{algorithm}[t]
\caption{Lattice-constrained grid search (LGS).
Given weights $W$, layer inputs $X$, and a lattice $\mathcal{L}$, LGS constructs $K$ codebooks, each containing $k$ values from $\mathcal{L}$.
For each $t\in\mathcal{T}$, LGS alternates between group assignment and codebook optimization to reduce reconstruction error weighted by $\omega$.
After these updates converge, \textsc{SwapRefine} tests replacements from the lattice.
The returned codebooks minimize the full output reconstruction objective $E_t$ across the candidate scale targets.}
\label{alg:findgrids}
\begin{algorithmic}[1]
\REQUIRE Weights $W$, layer inputs $X$,
lattice $\mathcal{L}$, number of codebooks $K$,
codebook size $k$, scale targets $\mathcal{T}$
\OUTPUT Codebooks $\mathbf{C}^\star=\{C_j^\star\}_{j=1}^{K}$, with $C_j^\star\subseteq\mathcal{L}$

\STATE $H \gets X^\top X$
\FOR{$t \in \mathcal{T}$}
    \STATE $s_t \gets \textsc{GroupwiseScale}(W, t)$
    \STATE $\tilde W \gets W \oslash s_t$
    \STATE $\omega \gets s_t^2 \odot
    \operatorname{diag}(H)$

    \STATE $\mathbf{C}_t \gets
    \textsc{InitializeGrids}(\tilde W,\omega)$

    \REPEAT
        \REPEAT
            \STATE $a \gets
            \textsc{AssignGroups}(\tilde W,\mathbf{C}_t,\omega)$
            \STATE $\mathbf{C}_t \gets
            \textsc{OptimizeGrids}
            (\tilde W,a,\omega,\mathcal{L},k)$
        \UNTIL{weighted reconstruction loss converges}
        \STATE $\mathbf{C}_t \ \gets
        \textsc{SwapRefine}(\tilde W,\mathbf{C}_t,\omega,\mathcal{L})$
    \UNTIL{no reduction in the weighted reconstruction loss}

    \STATE $\Delta \gets
    \textsc{Quantize}(W;\mathbf{C}_t,s_t)
    -W$

    \STATE $E_t \gets
    \displaystyle
    \frac{\operatorname{tr}
    (\Delta H\Delta^\top)}
    {\operatorname{tr}
    (W H W^\top)}$

\ENDFOR

\STATE $t^\star \gets
\arg\min_{t\in\mathcal{T}} E_t$
\STATE \textbf{return} $\mathbf{C}_{t^\star}$
\end{algorithmic}
\end{algorithm}

We begin with the observation that the E8M0 scales provisioned by the OCP MX standard~\cite{mxspec} support a wider exponent range than LLM weight tensors typically require.
Figure~\ref{fig:scale_distribution} shows the distribution of scales over all linear layers of four models after grid search.
The evaluated weight groups all use scales within the range $[2^{-16},2^5]$; 
note that $5$ bits suffice to encode this range.
\mxpand{} uses the remaining available bits in the E8M0 scale encoding to select among codebooks.
The bits needed to represent the required scale range determine how many codebooks can be supported in practice.
The primary configuration studied in this work draws two codebooks from the E2M3 FP6 lattice, requiring one selector bit and leaving seven bits for the scale.
Because weights are quantized offline, one can verify that the resulting scale range fits within these seven bits before deployment.
At execution time, the $4$-bit indices are expanded into native MXFP6 operands and fed into the matrix cores, as discussed in Section~\ref{sec:kernel}.
We also evaluate four codebooks in Section~\ref{sec:experiments} (Table~\ref{tab:grids-2v4}), finding modest additional quality gains.

To construct $4$-bit codebooks directly on the FP6 lattice $\mathcal{L}$, we use lattice-constrained grid search (LGS) as described in Algorithm~\ref{alg:findgrids}.
The largest absolute value in each weight group is first mapped to a target magnitude $t$.
For each candidate $t\in\mathcal{T}$, \textsc{GroupwiseScale} derives a strictly positive power-of-two scale for each group $g$ of $32$ weights such that, for nonzero groups, the maximum absolute value of the normalized weights $\tilde W=W\oslash s_t$ is at or below $t$.
Intuitively, this allows the target grid maximum to vary independently of the codebook during its construction.
We compute $H=X^\top X$ from the layer inputs and use the coefficients $\omega=s_t^2\odot\operatorname{diag}(H)$ to weight reconstruction error throughout the grid search.
We search using this weighted error as a proxy, then select the codebooks using the full output reconstruction objective.

LGS alternates between assigning weight groups to codebooks and optimizing the codebooks over the FP6 lattice~\cite{elangovan2025lobcq,egiazarian2026grid}.
\textsc{InitializeGrids} supplies the initial codebooks; standard clustering initializations, such as $k$-means++~\cite{arthur2007kmeans}, can be used for this step.
\textsc{AssignGroups} selects the codebook that minimizes reconstruction error weighted by $\omega$.
\textsc{OptimizeGrids} updates each codebook $C_j$ using the dynamic programming solution of one-dimensional $k$-means~\citep{optimum_quantization_1965,HASSIN1991395,WU1991663,wang2011ckmeans}, restricting the values of $C_j$ such that $C_j \subseteq \mathcal{L}$.
After these updates converge, \textsc{SwapRefine} tests replacing each element in a codebook with a lattice value not already present, evaluating the weighted reconstruction loss while allowing codebooks to reselect their elements.
If a replacement reduces the loss, the alternating updates resume; otherwise, refinement terminates.
We compare the resulting codebooks across target magnitudes using the full output reconstruction objective $E_t$, normalized by the squared Frobenius norm of the original layer output, and return the codebooks associated with its minimum.
The resulting codebooks can be reused across the whole model or separately for each layer.
This only determines how many layers share the same set of codebooks; all weight groups within a layer use the same set $\mathbf{C}^{(\ell)}$.

\begin{algorithm}[t]
    \caption{Model quantization with LGS and RTN or GPTQ.
    Let $\Phi=\varphi^{(L)}\circ\dots\circ\varphi^{(1)}$ be an $L$-layer model with weights $W^{(\ell)}$ in layer $\ell$.
    For each layer, LGS constructs codebooks, after which RTN or GPTQ assigns a codebook and scale to each weight group.
    With GPTQ, these assignments are interleaved groupwise with error correction.
    The quantized layer produces the calibration inputs for the next layer.
    The primary configuration uses two codebooks, each containing $2^4$ values from the FP6 lattice $\mathcal{L}$.}
    \label{alg:overall}
    \begin{algorithmic}[1]
    \REQUIRE model $\Phi$, calibration data $X^{(0)}$, lattice $\mathcal{L}$, codebook count $K$ and size $k$, scale targets $\mathcal{T}$
    \OUTPUT quantized model $\hat\Phi$
    
    \FOR{$\ell = 1,\dots,L$}
        \STATE $\mathbf{C}^{(\ell)} \gets
        \textsc{LGS}(
        W^{(\ell)}, X^{(\ell-1)}, \mathcal{L}, K, k,
        \mathcal{T})$
        \COMMENT{Alg.~\ref{alg:findgrids}}
    
        \STATE $\hat W^{(\ell)} \gets
        \textsc{RTN/GPTQ}(W^{(\ell)}, X^{(\ell-1)};
        \mathbf{C}^{(\ell)})$
        \STATE $\hat\varphi^{(\ell)} \gets \varphi^{(\ell)}(\,\cdot\,;\hat W^{(\ell)})$
        \STATE $X^{(\ell)} \gets \hat\varphi^{(\ell)}(X^{(\ell-1)})$
    \ENDFOR
    
    \STATE $\hat\Phi \gets \hat\varphi^{(L)} \circ \dots \circ \hat\varphi^{(1)}$
    \STATE \textbf{return} $\hat\Phi$
    \end{algorithmic}
    \end{algorithm}

Algorithm~\ref{alg:overall} describes the composition with RTN or GPTQ.
Codebook construction precedes quantization of each layer.
Once the codebooks are determined, we assign a grid to each weight group by exhaustively searching the candidate codebooks and power-of-two scale offsets.
The offsets range from $2^{-3}$ to $2^3$ relative to the absmax-derived E8M0 scale, rounded up to the nearest power of two.
When using RTN, we quantize the group of weights to the nearest values for each grid and assign the grid with the lowest reconstruction error.
When using GPTQ, these assignments are made before the group's error is diffused into weights that remain unquantized.
Grid assignment is therefore interleaved groupwise with error correction, as in~\cite{egiazarian2026grid,amboage2026optimal}.
The quantized layer produces the calibration inputs used to process the next layer.

As shown in Section~\ref{sec:experiments}, LGS can also compose with blockwise Hadamard rotations, which can suppress outliers before quantization~\cite{egiazarian2026bridging,sanjeet2026pushing}.
In this case, weights and calibration inputs are rotated before LGS, RTN, or GPTQ.

\begin{figure*}[t!]
    \centering
    \includegraphics[width=\textwidth]{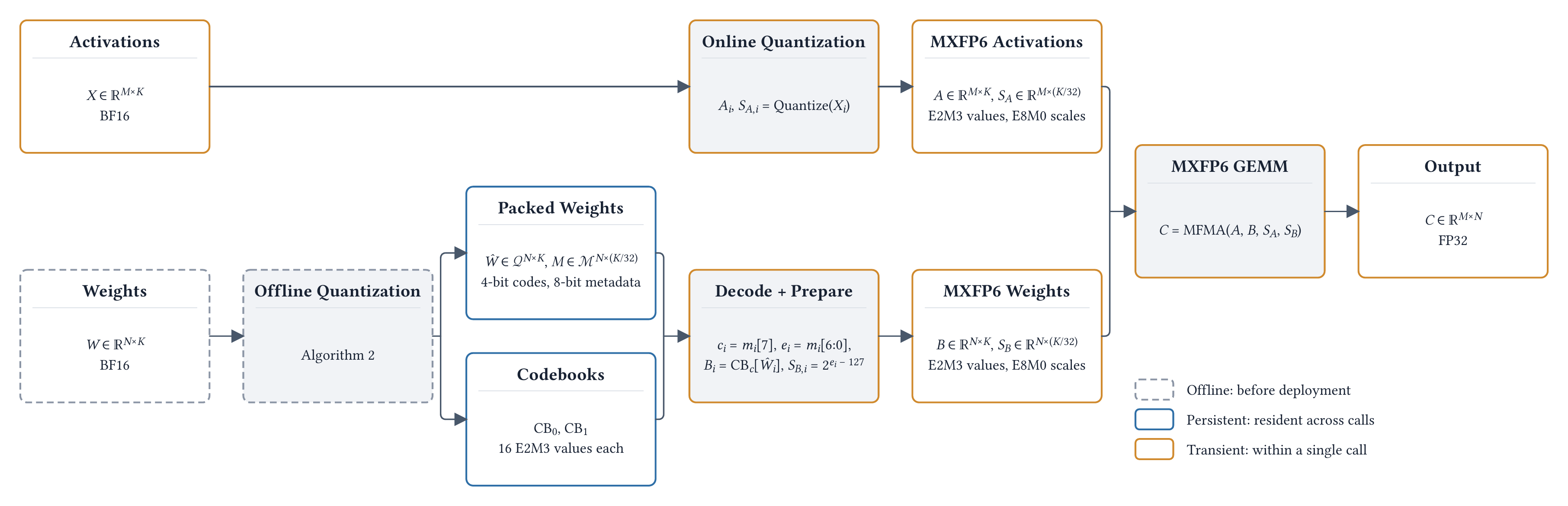}
    \caption{\mxpandfull{} dataflow.
  Offline quantization (Algorithm~\ref{alg:overall}) produces packed $4$-bit weight indices, one metadata byte per group of $32$ weights, and two or more codebooks retained during inference.
  Decode + Prepare separates the codebook selector from the scale exponent in each metadata byte, then uses the selected codebook to expand the indices into FP6 weight values.
  Activations are quantized online to MXFP6.
  The GEMM consumes the expanded weight values and quantized activations with their E8M0 scales, using block-scaled matrix arithmetic with FP32 accumulation, then converting the result to BF16.
The diagram uses the standard OCP E8M0 bias of $127$; software can shift the represented scale range by rebiasing the exponent.\textsuperscript{\ref{fn:scale-rebias}}
  Outlines distinguish offline processing, persistent data retained across calls, and transient operands produced during a call.
  Section~\ref{sec:kernel} describes implementations of this dataflow.}
    \label{fig:grid-games}
  \end{figure*}

\section{Kernel Design}
\label{sec:kernel}

Our MXFP6 GEMM builds on the HipKittens dense-FP6 kernel~\cite{hu2026hipkittens}, reusing its
direct-to-LDS loads, swizzled LDS layouts, double-buffered pipeline, interleaved load/MFMA
schedule, and chiplet-aware workgroup ordering. That kernel computes an unscaled FP6 product,
so we add the MX scale path: E8M0 scales are pre-permuted on the host into a lane-coalesced
layout, each lane fetches four K-steps of scales via a 128-bit load directly into
registers, bypassing LDS.
These loads are software-pipelined one group ahead so their latency overlaps MFMA work. Operands are stored tile-major, so every
$128\times128$ tile is a contiguous bit-dense FP6 block that the \mxpand{} decoder writes
directly. A two-plane LDS addressing scheme splits FP6 operand reads into register-aligned
128- and 64-bit accesses. 

\mxpand{} separates compact weight storage from native low-precision arithmetic through weight expansion, following the dataflow in Figure~\ref{fig:grid-games}.
Our kernels represent each persistent weight as a $4$-bit index into one of two E2M3 codebooks.
Two indices are packed into a byte, while each group of $32$ weights shares a metadata byte containing a codebook selector and scale exponent, giving $17$ bytes per weight group and $4.25$ bits per value.
To unpack this representation for computation, we explore two expansion strategies: tile-local expansion unpacks tiles of weight indices within the compute kernel, while decode-once expansion prepares a transient MXFP6 weight operand for reuse across the GEMM.
Both strategies operate on packed MXFP6 activations.

The central kernel decision is where the compact weight representation becomes a native MXFP6 operand.
We design the expansion strategies around three principles: retain packed weight indices until computation needs them, reuse expanded weights across as much computation as resources permit, and avoid synchronization costs that outweigh the savings from reduced expansion.

\paragraph{Data layout and operand preparation.}
Both expansion strategies read the same packed weight layout and produce an MXFP6 operand compatible with native arithmetic.
We compute \(C=AB^\top\), where the activation matrix \(A\in\mathbb{R}^{M\times K}\) arrives at the GEMM in MXFP6 and the weight matrix is \(B\in\mathbb{R}^{N\times K}\).
\mxpandfull{} groups $32$ contiguous weights along $K$ within each row of \(B\).

The $4$-bit indices are stored as a row-major \(N\times(K/2)\) byte array.
Each byte packs the indices for consecutive even- and odd-$K$ weights in its low and high nibbles, respectively.
One metadata byte accompanies each $32$-weight group.
The metadata is stored as a row-major \((K/32)\times N\) byte array, with the \(N\) bytes for each $K$-group contiguous in memory.
The compact layout occupies \(17\) bytes per group, or \(4.25\) BPV.
The weights are quantized and packed once during the offline preprocessing described in Section~\ref{sec:method}.

In each metadata byte \(m\), the highest bit stores the codebook selector \(c\), and the remaining seven bits store the biased shared exponent \(e\).
CDNA4 scaled MFMA instructions interpret E8M0 scale bytes with an exponent bias of $127$, giving \(s=2^{e-127}\) after the selector bit is cleared~\cite{amd2025cdna4}.
Reserving the high bit for codebook selection leaves \(e\in[0,127]\), so this encoding natively represents shared-scale exponents in \([-127,0]\).
The scale range can be shifted in software with a packed integer addition to the exponent, for example to support scales greater than one as observed for Llama 3.1 70B (Figure~\ref{fig:scale_distribution}).\footnote{\label{fn:scale-rebias}More generally, a software exponent bias $b$ can be accommodated by passing $e+(127-b)$ to the hardware, provided the result remains a valid finite E8M0 encoding.
For example, $b=63$ represents exponents in $[-63,64]$ and requires adding $64$ after clearing the selector bit.
Four metadata bytes packed in a $32$-bit register $m_{4x}$ can be converted together as $\operatorname{sf}_{4x} = (m_{4x} \mathbin{\&} \texttt{0x7F7F7F7F}) + \texttt{0x40404040}$.}
Expansion uses \(c\) to select the codebook and translate each $4$-bit index into an E2M3 FP6 codeword.
It packs the decoded values into native operand words and passes \(e\), rather than the original metadata byte, as the E8M0 scale.
With $6$-bit values and one scale byte per $32$ values, a materialized expanded operand occupies \(6.25\) BPV.
With tile-local expansion, our \mxpand{} kernel produces native MXFP6 operands in registers and then consumes them without writing expanded weights to global memory.
With decode-once expansion, we instead materialize the expanded weight operand in a transient workspace before executing the GEMM.

\paragraph{Tile-local expansion.}
Tile-local expansion converts weights inside the compute kernel.
The kernels used in our evaluation move tiles of packed weight indices, their metadata, and the corresponding activations through a pipelined LDS ring.
While one tile is being decoded and used, a later tile can be loaded into another ring entry.
In registers, the kernel extracts the selector bit for codebook lookup and passes the remaining seven metadata bits as the E8M0 scale.
Vector operations unpack the $4$-bit indices into E2M3 values and repack them into the form required by native matrix arithmetic.
The resulting weight tile is consumed directly from registers, without writing an expanded copy to global memory.

To assess the latency overhead of codebook lookup and repacking, we construct a timing-only variant that forms matrix operands directly from the $4$-bit codes while retaining the same data movement, matrix instructions, and launch configuration.
This variant intentionally produces incorrect output and is used only for the timing comparison.
We use four projection shapes from Llama 3.1 405B: QKV combines the query, key, and value projections; output denotes the attention output projection; gate/up combines the feedforward gate and up projections; and down denotes the feedforward down projection (see Section~\ref{sec:projection-results}).
Removing lookup and repacking gives $1.05$--$1.24\times$ speedup across these projections and the tested token-row counts.
The effect varies with shape and $M$: QKV reaches $1.24\times$ at $M=128$, compared with $1.07\times$ at $M=512$.
For gate/up and down, the speedups remain approximately $1.20\times$ and $1.14\times$, respectively, at $M=1024$ and $2048$.
Because the implementations change with $M$ and removing instructions can alter scheduling, this comparison does not measure standalone conversion latency.

\paragraph{Decode-once expansion.}
Decode-once expansion converts the complete weight matrix before running the GEMM.
At each invocation, one thread processes each $32$-weight group, reading $16$ bytes of packed indices and one metadata byte and writing $24$ packed MXFP6 bytes to a workspace.
The GEMM reads the expanded MXFP6 weights from this workspace, avoiding repeated codebook conversion across workgroups.
Each call allocates the workspace in GPU memory through a caching allocator and releases the tensor after the GEMM; the allocator can reuse the underlying memory for subsequent layers as only one expanded workspace is live at a time.

Each layer retains the packed $4$-bit weight indices and metadata produced during weight preparation.
Tile-local kernels recover the codebook selector and E8M0 scale directly from this metadata.
For decode-once execution, the E8M0 scales are extracted once and retained in the layout required by the MXFP6 GEMM.
Each invocation reads the codebook selectors from the original metadata and expands the $4$-bit weight indices into packed FP6 weight values in a temporary workspace; the GEMM consumes these values together with the persistent scales.

To measure the added latency, we run the identical MXFP6 GEMM implementation with weights expanded before timing, then compare against weight conversion followed by that GEMM.
Using the same four projection shapes, standalone conversion takes $0.627$--$0.797\times$ the GEMM latency at $M=512$, falling to $0.058$--$0.070\times$ at $M=8192$.
For a fixed projection, weight decoding processes the same values regardless of $M$.
Increasing $M$ therefore amortizes this cost over more GEMM computation as additional activation rows reuse the expanded weights.

\paragraph{Workgroup geometry and operand reuse.}
The problem $C=AB^\top$ has shape $M\times N$, with projection dimensions $(N,K)$.
We divide the output into $M_t\times N_t$ tiles and assign one tile, together with a segment of $K$, to each workgroup.
Within a workgroup, AMD's scaled $16\times16\times128$ MFMA instruction multiplies $16\times128$ activation and weight operands and accumulates a $16\times16$ FP32 result.
A workgroup output tile therefore contains many such instruction results.
It advances through $K$ in steps of $128$ values, or four groups of $32$.

The tile-local GEMM kernel keeps each decoded $16\times128$ weight tile in registers and reuses it across the workgroup's activation rows.
For $M\leq128$, each weight tile is used by $\lceil M/16\rceil$ activation groups.
At $M=256$ and $M=512$, the shape-specific tuning selects $M_t=128$ for QKV and $M_t=256$ for output, gate/up, and down.
At $M=512$, QKV divides the rows among four workgroup tiles, while the other projections use two; each workgroup repeats the conversion for its rows.
The selected kernels use two or three LDS ring entries, depending on configuration.

The decode-once GEMM uses $M_t=N_t=256$.
At each $K$ step, a workgroup reads a $256\times128$ weight tile from the expanded workspace and applies it to $256$ activation rows.
Workgroups at different positions along $M$ may read the same weight tile, but they do not repeat its conversion because the expanded matrix is already available.

\begin{figure}[t]
  \centering
  \includegraphics[width=\columnwidth]{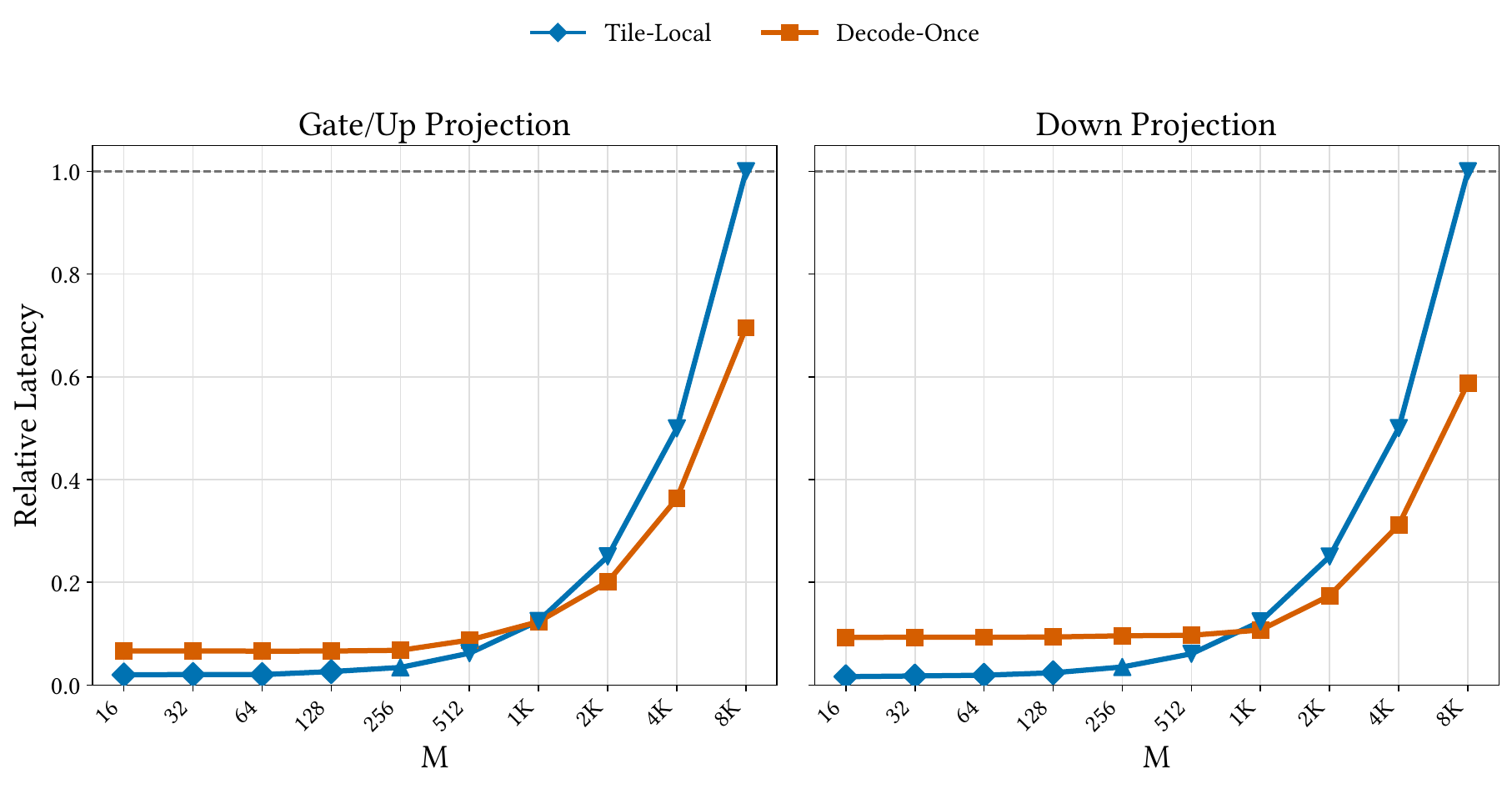}
  \caption{Expansion-boundary comparison for the 405B gate/up and down projections. Each panel normalizes latency to tile-local \mxpandfull{} at $M=8192$.}
  \label{fig:expansion-boundary}
\end{figure}

\begin{figure*}[!t]
  \centering
  \includegraphics[width=\linewidth]{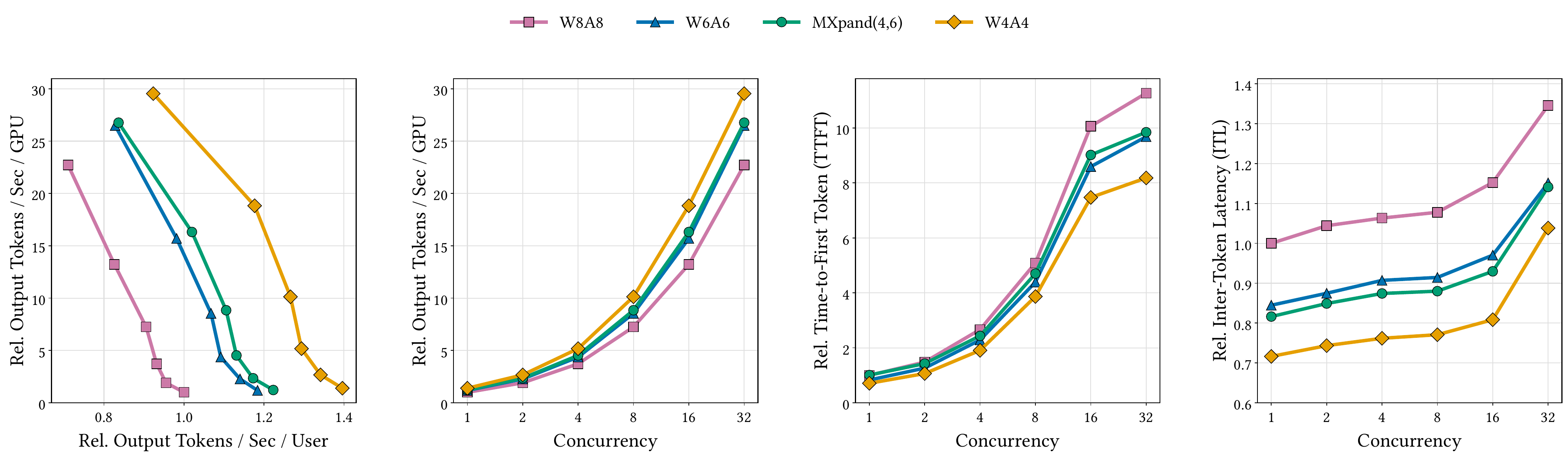}
  \caption{Single-GPU Llama 3.1 70B serving with $1024$ input and $1024$ output tokens per request. From left to right: relative output throughput versus relative interactivity, throughput versus concurrency, TTFT versus concurrency, and ITL versus concurrency. All metrics use MXFP8 at $C=1$ as the reference. We report the median of at least three runs per point. Higher throughput and interactivity are better; lower TTFT and ITL are better.}
  \label{fig:e2e-concurrency-70b}
\end{figure*}

\begin{figure*}[!t]
  \centering
  \includegraphics[width=\linewidth]{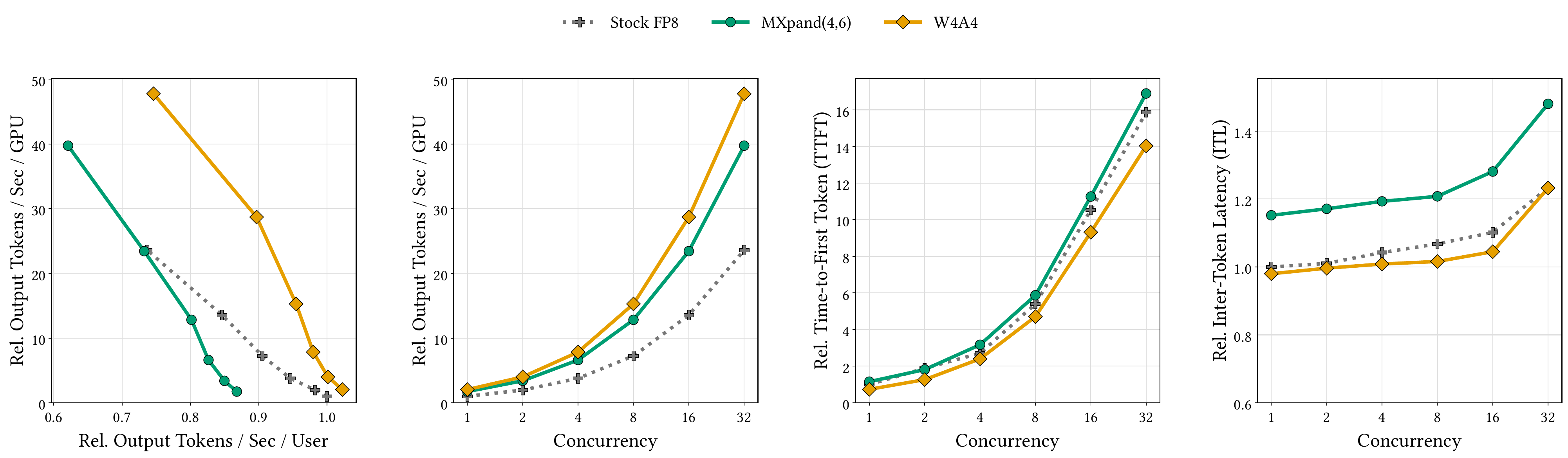}
  \caption{Llama 3.1 405B serving with $1024$ input and $1024$ output tokens per request. From left to right: relative output throughput per GPU versus relative interactivity, throughput versus concurrency, TTFT versus concurrency, and ITL versus concurrency. All metrics are normalized to an existing optimized FP8 reference at $C=1$. This ``Stock FP8'' uses 2 GPUs; \mxpand{} and MXFP4 use one. We report the median of three runs per point. Higher throughput and interactivity are better; lower TTFT and ITL are better.}
  \label{fig:e2e-concurrency-405b}
\end{figure*}

\paragraph{Limitations and trade-offs.}
\label{sec:kernel-diagnostics}
Tile-local expansion avoids a conversion launch and the global write and read of a complete expanded matrix, but it repeats conversion when multiple workgroup tiles use the same weights.
Decode-once adds the launch, workspace, and associated traffic, but converts each weight only once per GEMM invocation.
The preferred strategy therefore depends on how much reuse the chosen workgroup geometry provides.
Across all four evaluated projections, the measured crossover lies between $M=512$ and $M=1024$.
At $M=512$, tile-local latency is $0.60$--$0.82\times$ decode-once expansion plus GEMM; at $M=1024$, it is $1.01$--$1.16\times$.
Figure~\ref{fig:expansion-boundary} shows gate/up and down as representative cases; QKV and output have the same ordering at these sampled sizes.
Above $M=512$, however, the experiment repeats the selected $512$-row tile-local configuration.

\section{Experiments}
\label{sec:experiments}

We evaluate \mxpandfull{} performance at two scales: end-to-end model serving and kernel-level microbenchmarks.
We then assess its impact on model quality.

\subsection{End-to-End Serving}
\label{sec:e2e}

\paragraph{Setup.}
We evaluate Llama 3.1 70B and 405B~\cite{grattafiori2024llama3} on AMD Instinct\texttrademark{} MI355X GPUs using SGLang v0.5.21 with ROCm\texttrademark{} 7.2.
Each request contains $1024$ input tokens and generates $1024$ output tokens.
Concurrency $C$ is the number of requests served simultaneously.
We execute all linear-projection layers within the transformer blocks at low precision (\textit{e.g.}, QKV and down projection layers).
We do not modify embeddings, the output head, attention, or normalization, and retain a BF16 KV cache.
For the end-to-end analysis, we assume offline weight quantization and exclude online Hadamard rotations.
Note that rotations that can be absorbed into adjacent weight tensors add no operations to the execution graph~\cite{ashkboos2024quarot,liu2025spinquant,sanjeet2026pushing}.
Activations are quantized online.
The 70B study compares \mxpandfull{} with MXFP8, MXFP6, and MXFP4 baselines on one GPU, using MXFP8 at $C=1$ as the normalization reference.
Throughout, the baselines use the same format for weights and activations.
For 405B, MXFP8 and MXFP6 weights exceed single-GPU memory capacity (Figure~\ref{fig:405b_single_gpu_model_analysis}), so we compare single-GPU \mxpand{} and MXFP4 against an existing optimized FP8 implementation using tensor parallelism across two GPUs ($\mathrm{TP}=2$), denoted ``stock FP8.''
Stock FP8 uses E4M3 weights and activations with one static scale per tensor; its measurements at $C=1$ provide the normalization reference.

\begin{figure*}[!t]
  \centering
  \includegraphics[width=0.98\textwidth]{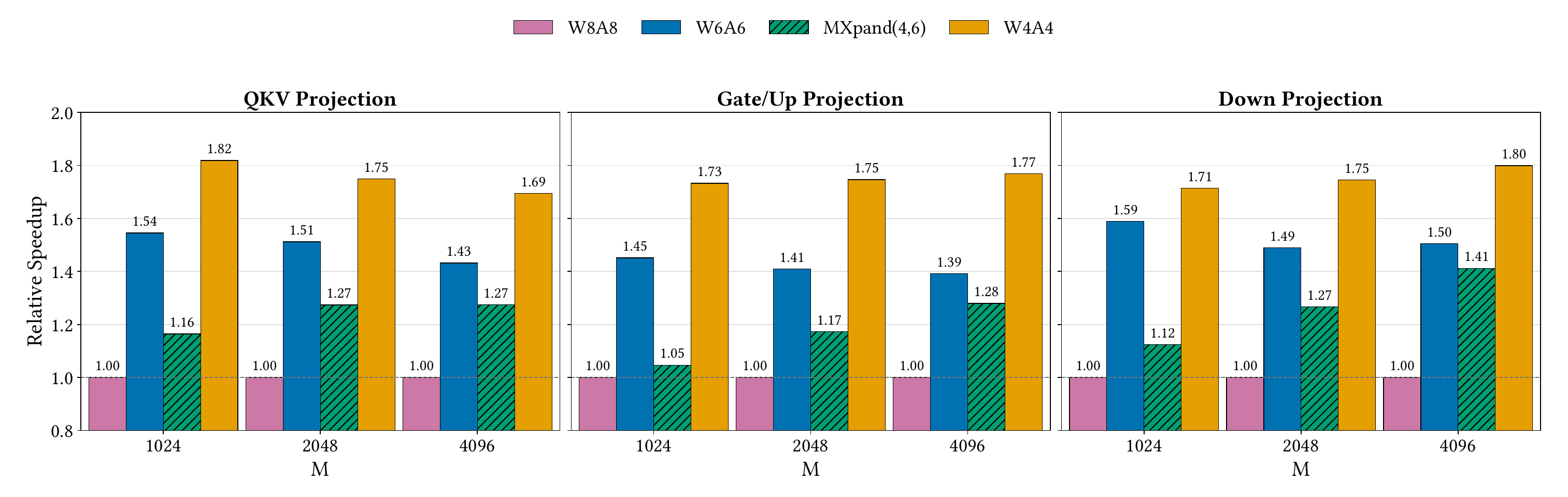}
  \caption{Llama 3.1 405B prefill kernel speedup for QKV, gate/up, and down, with $M\in\{1024,2048,4096\}$.
Speedup is MXFP8 latency divided by the tested implementation's latency at the same projection and $M$.
\mxpand{} timing includes weight expansion and the subsequent MXFP6 GEMM.
Higher is better.}
  \label{fig:405b-prefill-kernels}
\end{figure*}

\begin{figure*}[!t]
  \centering
  \includegraphics[width=0.98\textwidth]{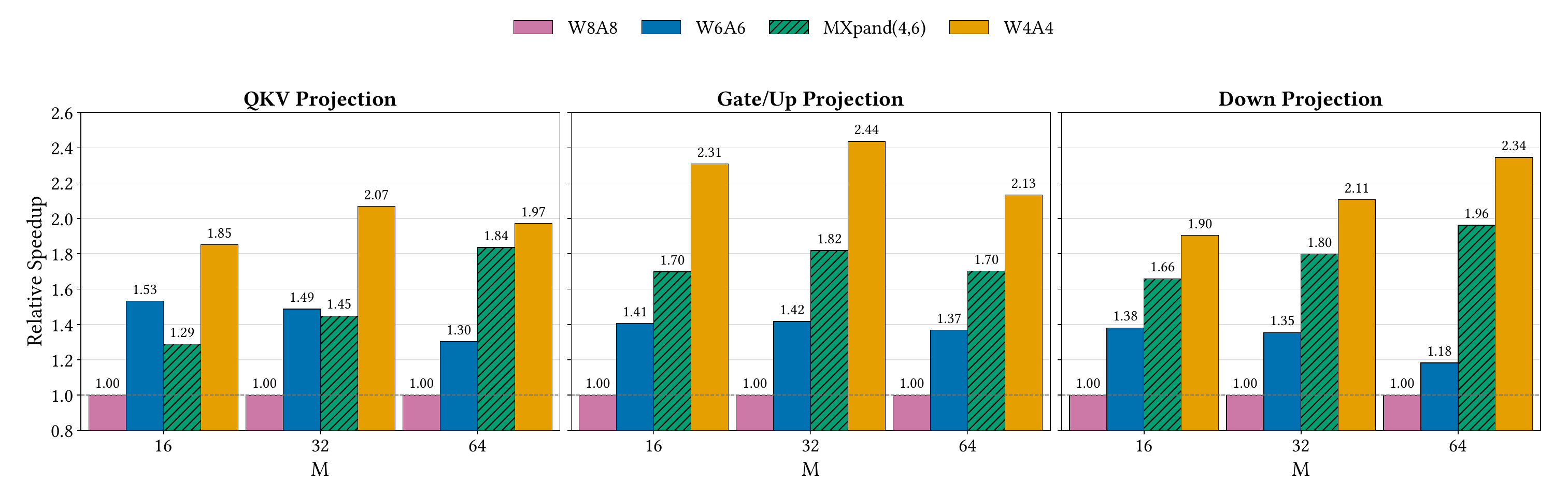}
  \caption{Llama 3.1 405B decode kernel speedup for QKV, gate/up, and down, with $M\in\{16,32,64\}$.
Speedup is MXFP8 latency divided by the tested implementation's latency at the same projection and $M$.
\mxpand{} decodes weights within the routed GEMV, and timing includes required split-K reduction.
Higher is better.}
  \label{fig:405b-decode-kernels}
\end{figure*}

\paragraph{Metrics and interpretation.}
Output throughput is the number of completed output tokens divided by the measured wall-clock time and GPU count.
Time to first token (TTFT) measures request submission to the first output token, while end-to-end latency measures submission to completion.
For each request, inter-token latency (ITL) is the generation time after the first token divided by the number of remaining output tokens.
We report median output throughput across runs; for latency, we first take the median across requests within each run, then the median across at least three runs.
Relative throughput, TTFT, and ITL are normalized to the corresponding reference measurement at $C=1$: MXFP8 on one GPU for 70B and stock FP8 on two GPUs for 405B.
We define interactivity as end-to-end output tokens per second per user.
Because every request generates $1024$ output tokens, relative interactivity equals the reference end-to-end latency divided by the measured end-to-end latency.
Higher throughput and interactivity indicate more aggregate work and faster request completion, respectively; lower TTFT and ITL indicate faster initial response and token generation, respectively.

\paragraph{Model residency.}
\mxpand{} retains the $4.25$ BPV weight storage of MXFP4, enabling single-GPU execution of Llama 3.1 405B with MXFP6 arithmetic (Figure~\ref{fig:405b_single_gpu_model_analysis}).
In contrast, MXFP6 and MXFP8 weights exceed the available GPU memory.
\mxpand{} keeps packed weight indices in GPU memory and, for large-$M$ workloads (\textit{e.g.}, prefill), expands them into a transient workspace before executing the MXFP6 GEMM, as discussed in Section~\ref{sec:kernel}; its measured peak resident memory, including allocated transient workspace, is approximately $2.8\%$ higher than MXFP4.
This makes MXFP6 arithmetic available for 405B serving when the deployment must fit on one GPU.

\paragraph{70B serving.}
Figure~\ref{fig:e2e-concurrency-70b} compares \mxpand{} with MXFP4 and MXFP6 Llama 3.1 70B on one GPU, using MXFP8 at $C=1$ as the normalization reference.
At matching concurrency, \mxpand{} delivers $1.01$--$1.04\times$ the output throughput of MXFP6, with $0.96$--$0.99\times$ its end-to-end latency and $1.02$--$1.22\times$ its TTFT.
Relative to MXFP4, \mxpand{} delivers $0.87$--$0.91\times$ throughput, with $1.10$--$1.15\times$ end-to-end latency and $1.20$--$1.42\times$ TTFT.
By linearly interpolating between neighboring measured points, we estimate that \mxpand{} provides $17.4\times$ the output throughput of MXFP8 at $C=1$ for the same interactivity.
The corresponding estimated throughput ratios for MXFP6 and MXFP4 are $14.2\times$ and $26.3\times$, respectively.
Across the evaluated operating points, \mxpand{} Pareto-dominates MXFP6 in throughput and interactivity while using less weight storage.
Relative to MXFP4, \mxpand{} trades serving performance for higher model quality; Section~\ref{sec:model-quality} evaluates this quality benefit separately across six models.

\paragraph{405B serving.}
Figure~\ref{fig:e2e-concurrency-405b} compares \mxpand{} with MXFP4 when serving Llama 3.1 405B on one GPU.
Since MXFP6 and MXFP8 weights exceed single-GPU memory capacity (Figure~\ref{fig:405b_single_gpu_model_analysis}), we use a different normalization reference from the 70B comparison: an existing FP8 implementation optimized for tensor parallelism across two GPUs, denoted stock FP8.
At matching concurrency, \mxpand{} delivers $1.69$--$1.77\times$ the throughput per GPU of stock FP8, with $1.13$--$1.19\times$ its end-to-end latency and $0.96$--$1.17\times$ its TTFT.
Relative to MXFP4, \mxpand{} delivers $0.82$--$0.85\times$ throughput, with $1.18$--$1.23\times$ end-to-end latency and $1.20$--$1.57\times$ TTFT.
The two-GPU stock FP8 baseline provides higher estimated throughput per GPU at matched interactivity within the overlapping range, while single-GPU \mxpand{} reaches higher throughput at lower interactivity.
\mxpand{} offers a way to serve 405B with MXFP6 arithmetic on one GPU when the additional latency is acceptable; stock FP8 remains preferable for throughput at matched interactivity when two GPUs are available.

\subsection{Microbenchmarks}
\label{sec:projection-results}

\paragraph{Setup.}
We benchmark four projection shapes from Llama 3.1 405B.
QKV combines the query, key, and value projections; output denotes the attention output projection; gate/up combines the feedforward gate and up projections; and down denotes the feedforward down projection.
Each kernel computes $AB^\top$, where $A\in\mathbb{R}^{M\times K}$ contains activations and $B\in\mathbb{R}^{N\times K}$ contains weights.
The weight dimensions $(N,K)$ are $(18432,16384)$ for QKV, $(16384,16384)$ for output, $(106496,16384)$ for gate/up, and $(16384,53248)$ for down.
We choose $M\in\{1024,2048,4096\}$ to represent prefill workloads and $M\in\{16,32,64\}$ to represent decode workloads.
Figures~\ref{fig:405b-prefill-kernels} and~\ref{fig:405b-decode-kernels} show QKV, gate/up, and down. All inputs are prepared before timing: MXFP4, MXFP6, and MXFP8 receive packed operands and scales, while \mxpand{} receives packed MXFP6 activations and packed $4$-bit weight indices. Measurements include weight expansion and any required split-K reduction, but exclude online activation quantization. All kernels produce BF16 outputs. We tune each kernel for each projection shape and $M$, reporting the fastest measured implementation after averaging latencies across two GPUs. We report speedup relative to MXFP8 for each projection and $M$.

\begin{table}[t]
\centering
\caption{Codebook construction for \mxpandfull{}, evaluated with FP6 activations across six Llama3 and Qwen3 models.
We evaluate each recipe with RTN or GPTQ, with and without blockwise Hadamard rotations.
Avg is mean accuracy across six downstream benchmarks; Rec. is accuracy divided by the corresponding BF16 accuracy for each model, then averaged across models.
All columns report means across models.
KL entries are multiplied by $10^2$.}
\label{tab:wa-adapative-small}

\setlength{\tabcolsep}{3pt}
\renewcommand{\arraystretch}{1.05}

\begingroup
\fontsize{9}{10.5}\selectfont
\begin{tabular}{lccccc}
\toprule
Method
& EAR$\uparrow$
& KL$_{\mathrm{C4}}\downarrow$
& KL$_{\mathrm{W2}}\downarrow$
& Avg$\uparrow$
& Rec.$\uparrow$ \\
\midrule

\textit{BF16}
& \textit{1.0000}
& \textit{0.00}
& \textit{0.00}
& \textit{74.43}
& \textit{100.00\%} \\

\midrule
\multicolumn{6}{l}{\textit{RTN}} \\
PO2(NF4)
& 0.9121 & 6.29 & 10.61 & 72.05 & 96.56\% \\
LGS-R
& 0.9140 & 6.08 & 10.94 & 72.41 & 97.13\% \\
LGS-I
& 0.9090 & 7.05 & 11.51 & 71.75 & 96.18\% \\
LGS
& \textbf{0.9217} & \textbf{4.94} & \textbf{8.71} & \textbf{72.96} & \textbf{97.85\%} \\

\midrule
\multicolumn{6}{l}{\textit{RTN with Hadamard rotations}} \\
PO2(NF4)
& 0.9146 & 6.05 & 10.03 & 72.21 & 96.77\% \\
LGS-R
& \textbf{0.9184} & \textbf{5.49} & \textbf{9.44} & 72.31 & 97.02\% \\
LGS-I
& 0.9183 & 5.50 & 9.55 & 72.34 & 97.02\% \\
LGS
& 0.9183 & 5.50 & 10.00 & \textbf{72.53} & \textbf{97.24\%} \\

\midrule
\multicolumn{6}{l}{\textit{GPTQ}} \\
PO2(NF4)
& 0.9368 & 3.33 & 6.43 & 72.94 & 97.85\% \\
LGS-R
& 0.9392 & 3.06 & 6.03 & \textbf{73.38} & \textbf{98.51\%} \\
LGS-I
& 0.9393 & 3.07 & 6.34 & 73.18 & 98.20\% \\
LGS
& \textbf{0.9402} & \textbf{2.95} & \textbf{5.77} & 73.21 & 98.23\% \\

\midrule
\multicolumn{6}{l}{\textit{GPTQ with Hadamard rotations}} \\
PO2(NF4)
& 0.9461 & 2.46 & 4.75 & 73.42 & 98.53\% \\
LGS-R
& 0.9482 & 2.27 & 4.57 & 73.58 & 98.80\% \\
LGS-I
& \textbf{0.9485} & \textbf{2.25} & 4.43 & \textbf{73.62} & \textbf{98.86\%} \\
LGS
& 0.9484 & \textbf{2.25} & \textbf{4.41} & 73.45 & 98.61\% \\

\bottomrule
\end{tabular}
\endgroup
\end{table}

\paragraph{Prefill.}
For the evaluated prefill workloads, we use the decode-once kernel to expand packed weight indices into an MXFP6 workspace for reuse across the matrix multiplication, following the analysis in Section~\ref{sec:kernel}.
Increasing $M$ increases the computation performed with the decoded weights, amortizing expansion over more token rows.
Across the three projection shapes and three prefill sizes, \mxpand{} achieves $1.05$--$1.41\times$ speedup over MXFP8 (Figure~\ref{fig:405b-prefill-kernels}).
Native MXFP6 remains faster, but the relative overhead of \mxpand{} decreases with $M$ for every projection.
For example, \mxpand{} speedup over MXFP8 increases from $1.12\times$ at $M=1024$ to $1.41\times$ at $M=4096$ for the down projection; the corresponding latency overhead relative to MXFP6 decreases from approximately $41\%$ to $7\%$.
Decode-once expansion becomes more attractive as larger prefill workloads amortize conversion over more computation.

\begin{table}[t]
\centering
\caption{Model-quality comparison with RTN across six Llama3 and Qwen3 models.
Method identifies the weight representation or codebook construction recipe; Act. identifies the activation format.
Avg is mean accuracy across the six downstream benchmarks; Rec. is accuracy divided by the corresponding BF16 accuracy for each model, then averaged across models.
All columns report means across models.
KL entries are multiplied by $10^2$.
Bold indicates the best results among the methods in each panel.}
% See Appendix~\ref{app:per-model} for results for each model and variation across seeds.}
\label{tab:all-methods-rtn}

\setlength{\tabcolsep}{1.65pt}
\renewcommand{\arraystretch}{1.05}

\begingroup
\fontsize{9}{10.5}\selectfont
\begin{tabular}{llccccc}
\toprule
Method
& Act.
& EAR$\uparrow$
& KL$_{\mathrm{C4}}\downarrow$
& KL$_{\mathrm{W2}}\downarrow$
& Avg$\uparrow$
& Rec.$\uparrow$ \\
\midrule

\textit{BF16} & \textit{BF16}
& \textit{1.0000}
& \textit{0.00}
& \textit{0.00}
& \textit{74.43}
& \textit{100.00\%} \\

\midrule
\multicolumn{7}{l}{\textit{RTN}} \\
MXFP6 & MXFP6 & 0.9625 & 1.03 & 2.85 & 74.09 & 99.52\% \\
\midrule
LGS & MXFP6
& \textbf{0.9217} & \textbf{4.94} & \textbf{8.71} & \textbf{72.96} & \textbf{97.85\%} \\
PO2(NF4) & MXFP6
& 0.9121 & 6.29 & 10.61 & 72.05 & 96.56\% \\
NVFP4 & NVFP4
& 0.9091 & 6.59 & 11.01 & 71.89 & 96.36\% \\
MXFP4 & MXFP6
& 0.9064 & 7.11 & 11.94 & 71.69 & 96.06\% \\
MXFP4 & MXFP4
& 0.8499 & 17.70 & 25.29 & 66.82 & 89.07\% \\

\midrule
\multicolumn{7}{l}{\textit{RTN with Hadamard rotations}} \\
MXFP6 & MXFP6
& 0.9660 & 0.88 & 2.44 & 74.06 & 99.48\% \\
\midrule
LGS & MXFP6
& \textbf{0.9183} & \textbf{5.50} & \textbf{10.00} & \textbf{72.53} & \textbf{97.24\%} \\
PO2(NF4) & MXFP6
& 0.9146 & 6.05 & 10.03 & 72.21 & 96.77\% \\
PO2(Sp87) & MXFP6
& 0.9129 & 6.27 & 10.90 & 72.14 & 96.75\% \\
MXFP4 & MXFP6
& 0.8997 & 8.42 & 14.16 & 71.16 & 95.31\% \\
MXFP4 & MXFP4
& 0.8660 & 14.77 & 22.58 & 68.19 & 91.05\% \\

\bottomrule
\end{tabular}
\endgroup
\end{table}

\begin{table}[t]
\centering
\caption{Model-quality comparison with GPTQ across six Llama3 and Qwen3 models.
Method identifies the weight representation or codebook construction recipe; Act. identifies the activation format.
Avg is mean accuracy across the six downstream benchmarks; Rec. is accuracy divided by the corresponding BF16 accuracy for each model, then averaged across models.
All columns report means across models.
KL entries are multiplied by $10^2$.
Bold indicates the best results among the methods in each panel.}
% See Appendix~\ref{app:per-model} for results for each model and variation across seeds.}
\label{tab:all-methods-gptq}

\setlength{\tabcolsep}{1.65pt}
\renewcommand{\arraystretch}{1.05}

\begingroup
\fontsize{9}{10.5}\selectfont
\begin{tabular}{llccccc}
\toprule
Method
& Act.
& EAR$\uparrow$
& KL$_{\mathrm{C4}}\downarrow$
& KL$_{\mathrm{W2}}\downarrow$
& Avg$\uparrow$
& Rec.$\uparrow$ \\
\midrule

\textit{BF16} & \textit{BF16}
& \textit{1.0000}
& \textit{0.00}
& \textit{0.00}
& \textit{74.43}
& \textit{100.00\%} \\

\midrule
\multicolumn{7}{l}{\textit{GPTQ}} \\
MXFP6 & MXFP6
& 0.9657 & 0.86 & 2.44 & 74.14 & 99.60\% \\
\midrule
LGS & MXFP6
& \textbf{0.9402} & \textbf{2.95} & \textbf{5.77} & \textbf{73.21} & \textbf{98.23\%} \\
PO2(NF4) & MXFP6
& 0.9368 & 3.33 & 6.43 & 72.94 & 97.85\% \\
MXFP4 & MXFP6
& 0.9295 & 4.19 & 7.89 & 72.75 & 97.57\% \\
NVFP4 & NVFP4
& 0.9203 & 5.07 & 8.98 & 72.25 & 96.84\% \\
MXFP4 & MXFP4
& 0.8648 & 14.23 & 21.50 & 68.09 & 90.85\% \\

\midrule
\multicolumn{7}{l}{\textit{GPTQ with Hadamard rotations}} \\
MXFP6 & MXFP6
& 0.9722 & 0.58 & 1.69 & 74.14 & 99.61\% \\
\midrule

LGS & MXFP6
& \textbf{0.9484} & \textbf{2.25} & \textbf{4.41} & \textbf{73.45} & \textbf{98.61\%} \\
PO2(NF4) & MXFP6
& 0.9461 & 2.46 & 4.75 & 73.42 & 98.53\% \\
PO2(Sp87) & MXFP6
& 0.9454 & 2.54 & 4.90 & 73.31 & 98.38\% \\
MXFP4 & MXFP6
& 0.9379 & 3.33 & 6.14 & 73.15 & 98.17\% \\
MXFP4 & MXFP4
& 0.8957 & 8.84 & 14.34 & 70.82 & 94.83\% \\

\bottomrule
\end{tabular}
\endgroup
\end{table}

\paragraph{Decode.}
For the evaluated decode workloads, we use tile-local expansion to expand tiles of packed weight indices into MXFP6 operands within the compute kernel, without materializing an expanded weight matrix in global memory, again following the analysis in Section~\ref{sec:kernel}.
Across the three projection shapes and three decode sizes, \mxpand{} achieves $1.29$--$1.96\times$ speedup over MXFP8 (Figure~\ref{fig:405b-decode-kernels}).
Its measured latency is lower than MXFP6 in seven of the nine cases, with exceptions at $M=16$ and $M=32$ for QKV.
For the down projection, \mxpand{} speedup over MXFP8 increases from $1.66\times$ at $M=16$ to $1.96\times$ at $M=64$.
At $M=64$, MXFP6 achieves $1.18\times$ speedup over MXFP8, giving \mxpand{} approximately $40\%$ lower latency.
Tile-local expansion provides efficient execution for the evaluated decode workloads without materializing expanded weights in global memory.

\subsection{Post-Training Quantization Results}
\label{sec:model-quality}

\paragraph{Setup.}
We compare quantization recipes for preserving model quality when encoding weights in the \mxpandfull{} format.
We evaluate these recipes on six models from the Qwen3~\citep{qwen3technicalreport} (Qwen3-8B), Qwen3.5~\citep{qwen3.5} (Qwen3.5-2B, 4B, 9B and 27B), and Llama3~\citep{grattafiori2024llama3} (Llama-3.2-3B-Instruct) families. We consider several quantization formats, including MXFP6 and MXFP4 applied to both weights and activations, as well as PO2(NF4), and PO2(Split87) grids \cite{egiazarian2026grid}.
We evaluate each configuration using three fixed random seeds and measure distributional similarity between the original BF16 model and its quantized counterpart using the expected acceptance rate (EAR) \cite{helcig2026statistically}, measured on C4~\citep{2019t5}, and the KL divergence between their output distributions, measured on C4 and WikiText-2~\citep{merity2016pointer}. 
Additionally, we use the LM-eval harness~\cite{eval-harness} to evaluate downstream performance on six benchmarks: LAMBADA-standard (LMB)~\citep{paperno2016lambada}, PIQA~\citep{bisk2020piqa}, HellaSwag 10-shot (HS10)~\citep{zellers2019hellaswag}, MMLU~\citep{hendrycks2020measuring}, IFEval-Prompt (IFE-P)~\citep{zhou2023instruction}, and GSM8K-CoT~\citep{cobbe2021training}.\footnote{Code for the experiments is available at \url{https://github.com/IST-DASLab/GridGames}.}
Appendix~\ref{app:per-model} reports results for each model and benchmark, including standard deviations across seeds.

\paragraph{Baselines.}
We compare various approaches to codebook construction to assess their effect on model accuracy.
As a reference baseline, we adapt the PO2(NF4) method of \citet{egiazarian2026grid}, which fixes a primary NF4 grid~\cite{dettmers2023qlora} and learns a complementary second grid.
We snap the resulting codebooks onto the FP6 lattice by rounding each codeword to the nearest E2M3 value.
We compare this baseline with LGS (Algorithm~\ref{alg:findgrids}), described in Section~\ref{sec:method}, which constructs $4$-bit codebooks directly on the E2M3 lattice to reduce output reconstruction error at each layer.
Two variants examine calibration and per-layer adaptation: (1) LGS-I instead reduces weight reconstruction error at each layer with $H=I$, and (2) LGS-R fits codebooks to one randomly selected weight tensor and reuses them across all models.
Each recipe is evaluated with direct round-to-nearest (RTN) quantization and with grid selection interleaved groupwise with GPTQ, both with and without blockwise Hadamard rotations (Table~\ref{tab:wa-adapative-small}).

Without error correction or Hadamard rotations, LGS achieves the lowest KL divergence, highest EAR, and highest downstream accuracy among these configurations.
With GPTQ and no rotation, LGS retains the lowest KL divergence and highest EAR, while LGS-R achieves the highest downstream accuracy.
With Hadamard rotations, the LGS variants perform similarly, indicating less benefit from per-layer adaptation.

\paragraph{4-bit weights and 6-bit activations.}
Tables~\ref{tab:all-methods-rtn} and~\ref{tab:all-methods-gptq} further compare approaches to codebook construction against native MXFP4 and MXFP6 representations.
Without error correction or rotations, LGS codebooks recover $97.85\%$ of BF16 accuracy, compared with $96.1\%$ for MXFP4 weights at the same storage and MXFP6 activation precision.
With GPTQ, the corresponding accuracy recovery values are $98.2\%$ and $97.6\%$, rising to $98.6\%$ and $98.2\%$ when also using blockwise Hadamard rotations.
In each setting, LGS also achieves the lowest C4 and WikiText-2 KL divergence among the displayed methods with $4.25$ BPV.

With GPTQ, Hadamard transforms improve KL divergence but yield smaller gains in downstream accuracy.
With RTN, blockwise Hadamard rotations are detrimental in some cases.
\citet{egiazarian2026bridging} further argue that rotations offer little benefit when the group maximum is already precise, as is the case for our E2M3 activations.
Uniform-precision MXFP6 (W6A6) retains higher model quality, albeit with increased weight storage of $6.25$ BPV.

\paragraph{Multiple grids.}
Finally, we investigate the effect of using more than two quantization grids. 
Our results show that increasing the number of available grids improves quantization performance (Table~\ref{tab:grids-2v4}).
Going from two to four grids improves EAR and both KL metrics in all
four settings, reducing KL$_{\text{C4}}$ by approximately 10\%.

\begin{table}[t]
\centering
\caption{Effect of the number of grids constructed by LGS, evaluated with FP6 activations across six Llama3 and Qwen3 models.
Each configuration is evaluated with RTN or GPTQ, with and without blockwise Hadamard rotations.
Avg is mean accuracy across the six downstream benchmarks; Rec. is accuracy divided by the corresponding BF16 accuracy for each model, then averaged across models.
All columns report means across models.
KL entries are multiplied by $10^2$.}
\label{tab:grids-2v4}

\setlength{\tabcolsep}{3pt}
\renewcommand{\arraystretch}{1.05}

\begingroup
\fontsize{9}{10.5}\selectfont
\begin{tabular}{lccccc}
\toprule
Method
& EAR$\uparrow$
& KL$_{\mathrm{C4}}\downarrow$
& KL$_{\mathrm{W2}}\downarrow$
& Avg$\uparrow$
& Rec.$\uparrow$ \\
\midrule

\textit{BF16}
& \textit{1.0000}
& \textit{0.00}
& \textit{0.00}
& \textit{74.43}
& \textit{100.00\%} \\

\midrule
\multicolumn{6}{l}{\textit{RTN}} \\
2 grids
& 0.9217 & 4.94 & 8.71 & \textbf{72.96} & \textbf{97.85\%} \\
4 grids
& \textbf{0.9253} & \textbf{4.49} & \textbf{8.21} & 72.71 & 97.54\% \\

\midrule
\multicolumn{6}{l}{\textit{RTN with Hadamard rotations}} \\
2 grids
& 0.9183 & 5.50 & 10.00 & 72.53 & 97.24\% \\
4 grids
& \textbf{0.9230} & \textbf{4.86} & \textbf{8.51} & \textbf{72.83} & \textbf{97.69\%} \\

\midrule
\multicolumn{6}{l}{\textit{GPTQ}} \\
2 grids
& 0.9402 & 2.95 & 5.77 & 73.21 & 98.23\% \\
4 grids
& \textbf{0.9432} & \textbf{2.65} & \textbf{5.40} & \textbf{73.32} & \textbf{98.38\%} \\

\midrule
\multicolumn{6}{l}{\textit{GPTQ with Hadamard rotations}} \\
2 grids
& 0.9484 & 2.25 & 4.41 & 73.45 & 98.61\% \\
4 grids
& \textbf{0.9510} & \textbf{2.02} & \textbf{4.03} & \textbf{73.60} & \textbf{98.81\%} \\

\bottomrule
\end{tabular}
\endgroup
\end{table}

\section{Conclusion}
\label{sec:conclusion}

Our experiments show that compact weight storage and a richer set of representable values can be combined with efficient execution using native low-precision arithmetic.
Two properties of current deployments make this possible:
(1) pre-trained LLM weights use only part of the E8M0 exponent range (Figure~\ref{fig:scale_distribution}), which
leaves at least one scale bit free for codebook selection; (2) the AMD
Instinct\texttrademark{} MI355X GPU executes MXFP4 and MXFP6 at the same
peak rate~\cite{amd2024cdna4whitepaper}. MXpand stores each weight as a 4-bit index into one of two
codebooks drawn from the FP6 lattice, which keeps the $4.25$ bits-per-value (BPV) of MXFP4. It then expands these indices into native MXFP6 operands.

\mxpand{} enables Llama3.1 405B to fit on a single AMD Instinct\texttrademark{} MI355X GPU, where MXFP6 and MXFP8 weights cannot (Figure~\ref{fig:405b_single_gpu_model_analysis}).
Furthermore, \mxpandfull{} delivers $1.74\times$ the output throughput per GPU of an existing optimized FP8 reference implementation in SGLang using two GPUs at concurrency $C=1$ (Figure~\ref{fig:e2e-concurrency-405b}).
Including weight expansion, its projection kernels achieve up to $1.41\times$ speedup over MXFP8 for the evaluated shapes and token-row counts representative of prefill, and up to $1.96\times$ for decode.
Across the six evaluated Llama3 and Qwen3 models quantized with GPTQ, LGS codebooks reach $98.2\%$ mean BF16 accuracy recovery, compared with $97.6\%$ for MXFP4 weights at the same weight storage and FP6 activation precision (Table~\ref{tab:all-methods-gptq}).

Several directions remain open. Additional selector bits enable more
codebooks, which improved quality in most evaluated configurations, at
the cost of a narrower scale range and more complex code for the expansion. The same
approach applies wherever hardware offers rate-matched formats of
different widths.
Future work could evaluate the native packed lookup instructions documented in the ISA for the AMD CDNA\texttrademark{} 5 Architecture~\cite{amd2026cdna5} to determine how effectively they reduce the decode and preparation costs of \mxpand{}.
More broadly, MXpand suggests that idle encoding capacity in standardized formats is an under-explored resource: codes designed around existing arithmetic can recover model quality without new datapaths.

\section*{Acknowledgments}
The authors thank Edward Tian of AMD for detailed reviews that improved the paper.
The model quality experiments were conducted in part with computational support from Verda Cloud, and the authors would like to thank Paul Chang in particular for his help throughout the project.

\bibliographystyle{ACM-Reference-Format}
\bibliography{references}

\onecolumn
\appendix
{
  \centering
  {\LARGE\bfseries Appendix\par}
  \vspace{1.2em}
}

\section{Per-model results}
\label{app:per-model}

In this section we provide the full per-model results that underlie the averages
reported in Tables~\ref{tab:wa-adapative-small}, ~\ref{tab:all-methods-rtn} and~\ref{tab:all-methods-gptq}.
Tables~\ref{tab:app-llama-3.2-3b-instruct-gptq}--\ref{tab:app-qwen3.5-27b-rtn}
report, for each of the six models (Llama-3.2-3B-Instruct, Qwen3-8B, and
Qwen3.5-2B/4B/9B/27B), the results with GPTQ or RTN, both with and without Hadamard rotations. In addition to the expected acceptance
rate (EAR) and the KL divergence to the BF16 model on C4 and WikiText-2, we list
the accuracy on each of the six downstream benchmarks (LAMBADA, PIQA,
HellaSwag, MMLU, IFEval and GSM8K-CoT), together with their average (Avg) and
the recovery of the BF16 average (Rec.). Besides LGS, the tables also include
its two variants, LGS-R and LGS-I. Every entry is the mean over three random
seeds, with the standard deviation across seeds shown as $\pm$.

\begin{table*}[p]
\centering
\providecommand{\pmstd}[1]{{\scriptsize$\pm$#1}}
\setlength{\tabcolsep}{2.5pt}
\renewcommand{\arraystretch}{1.0}
\caption{Results on \textbf{Llama-3.2-3B-Instruct} with GPTQ. Method identifies the weight representation or codebook construction recipe; Act. identifies the activation format. Benchmarks: Lambada-standard (LMB), PIQA, HellaSwag 10-shot (HS10), MMLU, IFEval-Prompt (IFE-P) and GSM8K-CoT (GSM8K); Avg is their mean and Rec. is Avg divided by the BF16 Avg. KL entries are multiplied by $10^2$. Each entry is the mean over 3 seeds $\pm$ the standard deviation (BF16: 1 run). Bold indicates the best mean among the displayed $4$-bit weight methods in each panel.}
\label{tab:app-llama-3.2-3b-instruct-gptq}
\resizebox{\textwidth}{!}{%
\begin{tabular}{llccccccccccc}
\toprule
Method & Act. & EAR$\uparrow$ & KL$_{\mathrm{C4}}\downarrow$ & KL$_{\mathrm{W2}}\downarrow$ & LMB$\uparrow$ & PIQA$\uparrow$ & HS10$\uparrow$ & MMLU$\uparrow$ & IFE-P$\uparrow$ & GSM8K$\uparrow$ & Avg$\uparrow$ & Rec.$\uparrow$ \\
\midrule
\textit{BF16} & \textit{BF16} & \textit{1.0000} & \textit{0.00} & \textit{0.00} & \textit{61.25} & \textit{76.99} & \textit{73.58} & \textit{62.21} & \textit{61.92} & \textit{71.19} & \textit{67.86} & \textit{100.00\%} \\
\midrule
\multicolumn{13}{l}{\textit{GPTQ}} \\
MXFP6 & MXFP6 & 0.9645\pmstd{0.0003} & 0.93\pmstd{0.02} & 1.01\pmstd{0.01} & 61.15\pmstd{0.05} & 76.95\pmstd{0.17} & 73.31\pmstd{0.06} & 61.71\pmstd{0.17} & 66.05\pmstd{1.02} & 69.72\pmstd{1.07} & 68.15\pmstd{0.38} & 100.43\%\pmstd{0.55} \\
\midrule
LGS & MXFP6 & \textbf{0.9303}\pmstd{0.0013} & \textbf{3.95}\pmstd{0.20} & \textbf{4.26}\pmstd{0.15} & \textbf{60.09}\pmstd{0.04} & 76.91\pmstd{0.51} & 72.25\pmstd{0.14} & \textbf{61.07}\pmstd{0.09} & 64.51\pmstd{0.96} & \textbf{68.36}\pmstd{1.43} & \textbf{67.20}\pmstd{0.21} & \textbf{99.03}\%\pmstd{0.30} \\
LGS-I & MXFP6 & 0.9287\pmstd{0.0016} & 4.19\pmstd{0.21} & 5.75\pmstd{0.20} & 58.74\pmstd{0.40} & 76.39\pmstd{0.14} & 72.27\pmstd{0.20} & 60.57\pmstd{0.30} & \textbf{65.87}\pmstd{0.83} & 68.31\pmstd{1.09} & 67.02\pmstd{0.16} & 98.77\%\pmstd{0.23} \\
LGS-R & MXFP6 & 0.9296\pmstd{0.0005} & 4.05\pmstd{0.07} & 5.05\pmstd{0.05} & 59.49\pmstd{0.85} & \textbf{77.13}\pmstd{0.49} & \textbf{72.32}\pmstd{0.09} & 60.11\pmstd{0.12} & 63.52\pmstd{0.38} & 66.69\pmstd{1.16} & 66.54\pmstd{0.11} & 98.07\%\pmstd{0.16} \\
MXFP4 & MXFP6 & 0.9171\pmstd{0.0008} & 5.70\pmstd{0.13} & 7.50\pmstd{0.07} & 59.51\pmstd{0.07} & 76.84\pmstd{0.23} & 71.82\pmstd{0.22} & 60.56\pmstd{0.45} & 63.77\pmstd{1.12} & 66.49\pmstd{1.22} & 66.50\pmstd{0.19} & 98.00\%\pmstd{0.28} \\
PO2(NF4) & MXFP6 & 0.9251\pmstd{0.0008} & 4.61\pmstd{0.08} & 5.20\pmstd{0.16} & 59.61\pmstd{0.23} & 76.61\pmstd{0.05} & 71.85\pmstd{0.18} & 60.23\pmstd{0.39} & 63.83\pmstd{1.67} & 65.73\pmstd{2.04} & 66.31\pmstd{0.59} & 97.72\%\pmstd{0.88} \\
NVFP4 & NVFP4 & 0.9112\pmstd{0.0005} & 6.26\pmstd{0.11} & 7.08\pmstd{0.10} & 59.82\pmstd{0.57} & 76.90\pmstd{0.51} & 71.40\pmstd{0.08} & 59.58\pmstd{0.10} & 62.17\pmstd{0.47} & 67.93\pmstd{0.79} & 66.30\pmstd{0.10} & 97.71\%\pmstd{0.15} \\
MXFP4 & MXFP4 & 0.8508\pmstd{0.0004} & 17.52\pmstd{0.12} & 21.32\pmstd{0.50} & 54.25\pmstd{0.71} & 75.17\pmstd{0.44} & 69.16\pmstd{0.08} & 56.24\pmstd{0.08} & 58.41\pmstd{0.49} & 55.77\pmstd{2.12} & 61.50\pmstd{0.48} & 90.64\%\pmstd{0.71} \\
\midrule
\multicolumn{13}{l}{\textit{GPTQ with Hadamard rotations}} \\
MXFP6 & MXFP6 & 0.9687\pmstd{0.0001} & 0.76\pmstd{0.02} & 0.76\pmstd{0.02} & 60.86\pmstd{0.25} & 76.44\pmstd{0.16} & 73.41\pmstd{0.19} & 61.91\pmstd{0.06} & 65.56\pmstd{2.31} & 70.13\pmstd{1.29} & 68.05\pmstd{0.43} & 100.29\%\pmstd{0.63} \\
\midrule
LGS-R & MXFP6 & 0.9352\pmstd{0.0005} & \textbf{3.47}\pmstd{0.03} & 3.82\pmstd{0.30} & \textbf{60.99}\pmstd{0.38} & 76.90\pmstd{0.27} & 72.12\pmstd{0.13} & 61.19\pmstd{0.13} & \textbf{65.99}\pmstd{1.96} & 67.25\pmstd{0.86} & \textbf{67.41}\pmstd{0.45} & \textbf{99.34}\%\pmstd{0.67} \\
LGS-I & MXFP6 & \textbf{0.9354}\pmstd{0.0010} & 3.48\pmstd{0.11} & \textbf{3.38}\pmstd{0.12} & 60.72\pmstd{1.01} & \textbf{77.20}\pmstd{0.24} & \textbf{72.35}\pmstd{0.12} & \textbf{61.23}\pmstd{0.18} & 64.63\pmstd{1.36} & 68.03\pmstd{0.81} & 67.36\pmstd{0.20} & 99.27\%\pmstd{0.30} \\
PO2(Sp87) & MXFP6 & 0.9316\pmstd{0.0004} & 3.88\pmstd{0.07} & 4.11\pmstd{0.31} & 59.64\pmstd{0.35} & 76.33\pmstd{0.14} & 72.14\pmstd{0.14} & 60.87\pmstd{0.10} & 64.63\pmstd{0.93} & \textbf{68.28}\pmstd{0.19} & 66.98\pmstd{0.19} & 98.71\%\pmstd{0.27} \\
LGS & MXFP6 & 0.9351\pmstd{0.0009} & \textbf{3.47}\pmstd{0.10} & 3.71\pmstd{0.24} & 60.21\pmstd{0.38} & 76.88\pmstd{0.25} & 72.09\pmstd{0.19} & 60.55\pmstd{0.28} & 64.82\pmstd{0.83} & 66.19\pmstd{0.83} & 66.79\pmstd{0.21} & 98.43\%\pmstd{0.31} \\
PO2(NF4) & MXFP6 & 0.9328\pmstd{0.0005} & 3.72\pmstd{0.01} & 3.95\pmstd{0.29} & 60.59\pmstd{0.73} & 76.71\pmstd{0.50} & 72.19\pmstd{0.08} & 61.06\pmstd{0.16} & 62.54\pmstd{1.85} & 67.50\pmstd{0.46} & 66.77\pmstd{0.16} & 98.40\%\pmstd{0.23} \\
MXFP4 & MXFP6 & 0.9215\pmstd{0.0006} & 5.16\pmstd{0.13} & 5.22\pmstd{0.08} & 59.56\pmstd{0.67} & 77.13\pmstd{0.31} & 71.62\pmstd{0.15} & 60.04\pmstd{0.32} & 62.97\pmstd{1.30} & 66.77\pmstd{0.64} & 66.35\pmstd{0.28} & 97.78\%\pmstd{0.41} \\
MXFP4 & MXFP4 & 0.8779\pmstd{0.0013} & 12.08\pmstd{0.31} & 13.18\pmstd{0.15} & 57.68\pmstd{0.47} & 76.17\pmstd{0.25} & 69.82\pmstd{0.08} & 57.39\pmstd{0.04} & 61.68\pmstd{2.51} & 63.66\pmstd{0.35} & 64.40\pmstd{0.33} & 94.90\%\pmstd{0.49} \\
\bottomrule
\end{tabular}%
}

\vspace{1.5em}

\caption{Results on \textbf{Llama-3.2-3B-Instruct} with RTN; same layout as Table~\ref{tab:app-llama-3.2-3b-instruct-gptq}.}
\label{tab:app-llama-3.2-3b-instruct-rtn}
\resizebox{\textwidth}{!}{%
\begin{tabular}{llccccccccccc}
\toprule
Method & Act. & EAR$\uparrow$ & KL$_{\mathrm{C4}}\downarrow$ & KL$_{\mathrm{W2}}\downarrow$ & LMB$\uparrow$ & PIQA$\uparrow$ & HS10$\uparrow$ & MMLU$\uparrow$ & IFE-P$\uparrow$ & GSM8K$\uparrow$ & Avg$\uparrow$ & Rec.$\uparrow$ \\
\midrule
\textit{BF16} & \textit{BF16} & \textit{1.0000} & \textit{0.00} & \textit{0.00} & \textit{61.25} & \textit{76.99} & \textit{73.58} & \textit{62.21} & \textit{61.92} & \textit{71.19} & \textit{67.86} & \textit{100.00\%} \\
\midrule
\multicolumn{13}{l}{\textit{RTN}} \\
MXFP6 & MXFP6 & 0.9605\pmstd{0.0004} & 1.15\pmstd{0.03} & 1.24\pmstd{0.01} & 61.19\pmstd{0.18} & 76.82\pmstd{0.55} & 73.30\pmstd{0.10} & 61.90\pmstd{0.14} & 65.93\pmstd{1.98} & 69.50\pmstd{0.36} & 68.11\pmstd{0.41} & 100.37\%\pmstd{0.61} \\
\midrule
LGS & MXFP6 & \textbf{0.9060}\pmstd{0.0008} & \textbf{6.98}\pmstd{0.16} & \textbf{7.51}\pmstd{0.13} & \textbf{59.13}\pmstd{0.43} & \textbf{77.20}\pmstd{0.22} & 71.99\pmstd{0.06} & \textbf{60.21}\pmstd{0.11} & \textbf{63.89}\pmstd{2.19} & \textbf{67.50}\pmstd{0.76} & \textbf{66.66}\pmstd{0.26} & \textbf{98.23}\%\pmstd{0.38} \\
MXFP4 & MXFP6 & 0.8931\pmstd{0.0003} & 9.09\pmstd{0.08} & 9.33\pmstd{0.05} & 57.42\pmstd{0.07} & 76.71\pmstd{0.05} & 71.44\pmstd{0.07} & 59.55\pmstd{0.06} & 62.85\pmstd{0.37} & 65.48\pmstd{0.72} & 65.57\pmstd{0.17} & 96.64\%\pmstd{0.25} \\
LGS-R & MXFP6 & 0.8969\pmstd{0.0002} & 8.59\pmstd{0.07} & 8.56\pmstd{0.07} & 57.87\pmstd{0.03} & 76.46\pmstd{0.21} & \textbf{72.15}\pmstd{0.13} & 59.14\pmstd{0.11} & 62.42\pmstd{2.83} & 64.87\pmstd{0.80} & 65.48\pmstd{0.39} & 96.51\%\pmstd{0.57} \\
NVFP4 & NVFP4 & 0.8974\pmstd{0.0006} & 8.41\pmstd{0.16} & 8.85\pmstd{0.02} & 58.48\pmstd{0.30} & 76.17\pmstd{0.25} & 71.65\pmstd{0.03} & 58.70\pmstd{0.16} & 61.74\pmstd{0.37} & 65.23\pmstd{1.08} & 65.33\pmstd{0.16} & 96.28\%\pmstd{0.24} \\
PO2(NF4) & MXFP6 & 0.8944\pmstd{0.0009} & 8.91\pmstd{0.21} & 9.57\pmstd{0.04} & 57.50\pmstd{0.34} & 75.92\pmstd{0.48} & 71.26\pmstd{0.09} & 58.08\pmstd{0.22} & 62.72\pmstd{1.82} & 62.77\pmstd{0.92} & 64.71\pmstd{0.38} & 95.36\%\pmstd{0.56} \\
LGS-I & MXFP6 & 0.8678\pmstd{0.0000} & 14.41\pmstd{0.11} & 14.93\pmstd{0.05} & 51.72\pmstd{0.30} & 75.23\pmstd{0.27} & 70.28\pmstd{0.14} & 56.58\pmstd{0.18} & 61.37\pmstd{0.74} & 61.97\pmstd{0.87} & 62.86\pmstd{0.28} & 92.63\%\pmstd{0.42} \\
MXFP4 & MXFP4 & 0.8347\pmstd{0.0006} & 21.42\pmstd{0.14} & 22.44\pmstd{0.13} & 52.17\pmstd{0.38} & 75.15\pmstd{0.19} & 68.60\pmstd{0.17} & 54.92\pmstd{0.21} & 59.21\pmstd{3.01} & 53.50\pmstd{1.69} & 60.59\pmstd{0.22} & 89.30\%\pmstd{0.33} \\
\midrule
\multicolumn{13}{l}{\textit{RTN with Hadamard rotations}} \\
MXFP6 & MXFP6 & 0.9607\pmstd{0.0002} & 1.20\pmstd{0.01} & 1.20\pmstd{0.01} & 60.59\pmstd{0.07} & 76.88\pmstd{0.33} & 73.38\pmstd{0.05} & 61.95\pmstd{0.25} & 65.25\pmstd{1.29} & 72.71\pmstd{1.91} & 68.46\pmstd{0.59} & 100.89\%\pmstd{0.87} \\
\midrule
LGS-I & MXFP6 & 0.8977\pmstd{0.0007} & 8.45\pmstd{0.14} & 8.86\pmstd{0.03} & \textbf{58.22}\pmstd{0.24} & 76.21\pmstd{0.13} & \textbf{72.07}\pmstd{0.15} & 58.69\pmstd{0.08} & 64.20\pmstd{1.49} & 66.16\pmstd{0.34} & \textbf{65.92}\pmstd{0.31} & \textbf{97.15}\%\pmstd{0.46} \\
LGS-R & MXFP6 & \textbf{0.9004}\pmstd{0.0005} & \textbf{8.09}\pmstd{0.11} & 8.70\pmstd{0.03} & 56.48\pmstd{0.18} & 76.12\pmstd{0.33} & 70.83\pmstd{0.09} & 59.46\pmstd{0.09} & \textbf{64.82}\pmstd{1.02} & \textbf{67.27}\pmstd{0.90} & 65.83\pmstd{0.31} & 97.01\%\pmstd{0.46} \\
LGS & MXFP6 & 0.8995\pmstd{0.0008} & 8.24\pmstd{0.18} & \textbf{8.37}\pmstd{0.02} & 57.21\pmstd{0.26} & \textbf{76.70}\pmstd{0.28} & 71.86\pmstd{0.09} & \textbf{59.62}\pmstd{0.17} & 63.96\pmstd{0.49} & 64.54\pmstd{0.64} & 65.65\pmstd{0.03} & 96.75\%\pmstd{0.05} \\
PO2(NF4) & MXFP6 & 0.8922\pmstd{0.0007} & 9.52\pmstd{0.14} & 9.36\pmstd{0.04} & 57.94\pmstd{0.11} & 76.24\pmstd{0.11} & 70.75\pmstd{0.07} & 58.46\pmstd{0.11} & 62.78\pmstd{0.38} & 63.91\pmstd{0.42} & 65.01\pmstd{0.09} & 95.81\%\pmstd{0.13} \\
PO2(Sp87) & MXFP6 & 0.8912\pmstd{0.0004} & 9.61\pmstd{0.10} & 10.25\pmstd{0.03} & 55.92\pmstd{0.10} & 75.32\pmstd{0.38} & 71.58\pmstd{0.11} & 59.15\pmstd{0.05} & 61.06\pmstd{0.21} & 65.88\pmstd{1.48} & 64.82\pmstd{0.18} & 95.53\%\pmstd{0.27} \\
MXFP4 & MXFP6 & 0.8769\pmstd{0.0007} & 12.55\pmstd{0.19} & 13.19\pmstd{0.04} & 55.61\pmstd{0.24} & 76.17\pmstd{0.14} & 70.31\pmstd{0.01} & 57.66\pmstd{0.08} & 58.90\pmstd{2.14} & 62.47\pmstd{1.14} & 63.52\pmstd{0.22} & 93.61\%\pmstd{0.32} \\
MXFP4 & MXFP4 & 0.8429\pmstd{0.0004} & 20.31\pmstd{0.25} & 21.47\pmstd{0.11} & 53.50\pmstd{0.51} & 75.03\pmstd{0.55} & 68.06\pmstd{0.04} & 54.66\pmstd{0.21} & 57.42\pmstd{1.36} & 54.38\pmstd{0.66} & 60.51\pmstd{0.17} & 89.18\%\pmstd{0.25} \\
\bottomrule
\end{tabular}%
}
\end{table*}

\begin{table*}[p]
\centering
\providecommand{\pmstd}[1]{{\scriptsize$\pm$#1}}
\setlength{\tabcolsep}{2.5pt}
\renewcommand{\arraystretch}{1.0}
\caption{Results on \textbf{Qwen3-8B} with GPTQ. Method identifies the weight representation or codebook construction recipe; Act. identifies the activation format. Benchmarks: Lambada-standard (LMB), PIQA, HellaSwag 10-shot (HS10), MMLU, IFEval-Prompt (IFE-P) and GSM8K-CoT (GSM8K); Avg is their mean and Rec. is Avg divided by the BF16 Avg. KL entries are multiplied by $10^2$. Each entry is the mean over 3 seeds $\pm$ the standard deviation (BF16: 1 run). Bold indicates the best mean among the displayed $4$-bit weight methods in each panel.}
\label{tab:app-qwen3-8b-gptq}
\resizebox{\textwidth}{!}{%
\begin{tabular}{llccccccccccc}
\toprule
Method & Act. & EAR$\uparrow$ & KL$_{\mathrm{C4}}\downarrow$ & KL$_{\mathrm{W2}}\downarrow$ & LMB$\uparrow$ & PIQA$\uparrow$ & HS10$\uparrow$ & MMLU$\uparrow$ & IFE-P$\uparrow$ & GSM8K$\uparrow$ & Avg$\uparrow$ & Rec.$\uparrow$ \\
\midrule
\textit{BF16} & \textit{BF16} & \textit{1.0000} & \textit{0.00} & \textit{0.00} & \textit{61.11} & \textit{77.97} & \textit{76.54} & \textit{72.90} & \textit{82.62} & \textit{91.51} & \textit{77.11} & \textit{100.00\%} \\
\midrule
\multicolumn{13}{l}{\textit{GPTQ}} \\
MXFP6 & MXFP6 & 0.9658\pmstd{0.0001} & 0.92\pmstd{0.02} & 1.32\pmstd{0.00} & 61.25\pmstd{0.10} & 77.51\pmstd{0.54} & 76.37\pmstd{0.05} & 72.72\pmstd{0.06} & 82.75\pmstd{0.70} & 90.75\pmstd{0.33} & 76.89\pmstd{0.11} & 99.72\%\pmstd{0.14} \\
\midrule
PO2(NF4) & MXFP6 & 0.9345\pmstd{0.0006} & 3.78\pmstd{0.09} & 5.30\pmstd{0.06} & 61.25\pmstd{0.57} & \textbf{77.60}\pmstd{0.47} & 75.10\pmstd{0.27} & 71.82\pmstd{0.42} & 81.39\pmstd{1.08} & 89.84\pmstd{0.66} & \textbf{76.17}\pmstd{0.29} & \textbf{98.78}\%\pmstd{0.37} \\
LGS-R & MXFP6 & 0.9368\pmstd{0.0000} & 3.51\pmstd{0.04} & 5.00\pmstd{0.02} & \textbf{61.52}\pmstd{0.71} & 76.91\pmstd{0.39} & 75.22\pmstd{0.01} & 71.70\pmstd{0.26} & 81.64\pmstd{0.70} & 88.91\pmstd{1.39} & 75.98\pmstd{0.49} & 98.54\%\pmstd{0.63} \\
MXFP4 & MXFP6 & 0.9283\pmstd{0.0004} & 4.60\pmstd{0.07} & 6.51\pmstd{0.04} & 60.55\pmstd{0.98} & 77.28\pmstd{0.36} & 75.35\pmstd{0.24} & 71.64\pmstd{0.28} & \textbf{82.26}\pmstd{1.03} & 88.80\pmstd{0.89} & 75.98\pmstd{0.21} & 98.54\%\pmstd{0.28} \\
LGS & MXFP6 & \textbf{0.9400}\pmstd{0.0002} & \textbf{3.17}\pmstd{0.04} & \textbf{4.48}\pmstd{0.01} & 60.84\pmstd{0.65} & 77.19\pmstd{0.35} & \textbf{75.50}\pmstd{0.15} & \textbf{71.97}\pmstd{0.15} & 81.82\pmstd{0.70} & 88.30\pmstd{1.23} & 75.94\pmstd{0.09} & 98.48\%\pmstd{0.11} \\
NVFP4 & NVFP4 & 0.9213\pmstd{0.0005} & 5.28\pmstd{0.12} & 7.44\pmstd{0.11} & 60.27\pmstd{0.63} & 77.00\pmstd{0.38} & 74.72\pmstd{0.18} & 71.25\pmstd{0.29} & 82.13\pmstd{0.91} & \textbf{89.92}\pmstd{0.66} & 75.88\pmstd{0.18} & 98.41\%\pmstd{0.24} \\
LGS-I & MXFP6 & 0.9367\pmstd{0.0003} & 3.53\pmstd{0.06} & 5.05\pmstd{0.05} & 61.30\pmstd{0.35} & 77.31\pmstd{0.27} & 75.06\pmstd{0.14} & 71.92\pmstd{0.29} & 82.13\pmstd{1.76} & 87.04\pmstd{1.71} & 75.79\pmstd{0.58} & 98.30\%\pmstd{0.75} \\
MXFP4 & MXFP4 & 0.8691\pmstd{0.0002} & 14.18\pmstd{0.11} & 19.13\pmstd{0.13} & 56.89\pmstd{0.45} & 76.08\pmstd{0.49} & 71.85\pmstd{0.04} & 68.18\pmstd{0.13} & 80.10\pmstd{1.20} & 86.30\pmstd{1.10} & 73.23\pmstd{0.47} & 94.98\%\pmstd{0.61} \\
\midrule
\multicolumn{13}{l}{\textit{GPTQ with Hadamard rotations}} \\
MXFP6 & MXFP6 & 0.9722\pmstd{0.0001} & 0.61\pmstd{0.01} & 0.87\pmstd{0.01} & 60.95\pmstd{0.08} & 77.49\pmstd{0.17} & 76.35\pmstd{0.14} & 72.93\pmstd{0.12} & 82.44\pmstd{0.49} & 90.40\pmstd{0.16} & 76.76\pmstd{0.10} & 99.55\%\pmstd{0.13} \\
\midrule
LGS-R & MXFP6 & 0.9491\pmstd{0.0002} & 2.33\pmstd{0.05} & 3.33\pmstd{0.01} & 60.53\pmstd{0.89} & 77.13\pmstd{0.32} & \textbf{75.82}\pmstd{0.11} & \textbf{72.42}\pmstd{0.29} & \textbf{82.32}\pmstd{1.20} & 90.75\pmstd{1.02} & \textbf{76.50}\pmstd{0.22} & \textbf{99.21}\%\pmstd{0.29} \\
PO2(NF4) & MXFP6 & 0.9465\pmstd{0.0002} & 2.57\pmstd{0.06} & 3.68\pmstd{0.01} & 61.10\pmstd{0.28} & 77.24\pmstd{0.68} & 75.48\pmstd{0.27} & 72.32\pmstd{0.24} & 81.76\pmstd{0.65} & \textbf{90.93}\pmstd{0.12} & 76.47\pmstd{0.20} & 99.17\%\pmstd{0.26} \\
LGS-I & MXFP6 & \textbf{0.9496}\pmstd{0.0002} & 2.28\pmstd{0.04} & 3.28\pmstd{0.02} & 60.57\pmstd{0.81} & 77.37\pmstd{0.16} & 75.69\pmstd{0.14} & 72.29\pmstd{0.06} & 82.07\pmstd{0.98} & 90.70\pmstd{0.68} & 76.45\pmstd{0.18} & 99.14\%\pmstd{0.24} \\
LGS & MXFP6 & \textbf{0.9496}\pmstd{0.0002} & \textbf{2.27}\pmstd{0.03} & \textbf{3.26}\pmstd{0.01} & \textbf{61.17}\pmstd{0.16} & 77.53\pmstd{0.16} & 75.81\pmstd{0.14} & 72.06\pmstd{0.10} & 80.96\pmstd{0.85} & 90.55\pmstd{0.24} & 76.35\pmstd{0.09} & 99.01\%\pmstd{0.12} \\
PO2(Sp87) & MXFP6 & 0.9462\pmstd{0.0002} & 2.59\pmstd{0.04} & 3.73\pmstd{0.04} & 61.05\pmstd{0.25} & \textbf{77.71}\pmstd{0.08} & 75.61\pmstd{0.15} & 72.04\pmstd{0.40} & 81.08\pmstd{0.75} & 90.07\pmstd{0.46} & 76.26\pmstd{0.18} & 98.90\%\pmstd{0.23} \\
MXFP4 & MXFP6 & 0.9392\pmstd{0.0005} & 3.39\pmstd{0.09} & 4.75\pmstd{0.08} & 60.59\pmstd{0.49} & 77.17\pmstd{0.51} & 75.34\pmstd{0.19} & 72.08\pmstd{0.40} & 81.39\pmstd{0.47} & 90.09\pmstd{0.35} & 76.11\pmstd{0.09} & 98.71\%\pmstd{0.12} \\
MXFP4 & MXFP4 & 0.8998\pmstd{0.0003} & 8.55\pmstd{0.12} & 11.97\pmstd{0.06} & 59.70\pmstd{0.55} & 76.19\pmstd{0.46} & 73.81\pmstd{0.38} & 70.15\pmstd{0.16} & 81.52\pmstd{1.82} & 88.30\pmstd{0.31} & 74.94\pmstd{0.19} & 97.19\%\pmstd{0.25} \\
\bottomrule
\end{tabular}%
}

\vspace{1.5em}

\caption{Results on \textbf{Qwen3-8B} with RTN; same layout as Table~\ref{tab:app-qwen3-8b-gptq}.}
\label{tab:app-qwen3-8b-rtn}
\resizebox{\textwidth}{!}{%
\begin{tabular}{llccccccccccc}
\toprule
Method & Act. & EAR$\uparrow$ & KL$_{\mathrm{C4}}\downarrow$ & KL$_{\mathrm{W2}}\downarrow$ & LMB$\uparrow$ & PIQA$\uparrow$ & HS10$\uparrow$ & MMLU$\uparrow$ & IFE-P$\uparrow$ & GSM8K$\uparrow$ & Avg$\uparrow$ & Rec.$\uparrow$ \\
\midrule
\textit{BF16} & \textit{BF16} & \textit{1.0000} & \textit{0.00} & \textit{0.00} & \textit{61.11} & \textit{77.97} & \textit{76.54} & \textit{72.90} & \textit{82.62} & \textit{91.51} & \textit{77.11} & \textit{100.00\%} \\
\midrule
\multicolumn{13}{l}{\textit{RTN}} \\
MXFP6 & MXFP6 & 0.9623\pmstd{0.0002} & 1.11\pmstd{0.02} & 1.58\pmstd{0.02} & 61.39\pmstd{0.12} & 77.66\pmstd{0.17} & 76.25\pmstd{0.03} & 72.59\pmstd{0.07} & 82.87\pmstd{0.77} & 91.43\pmstd{0.79} & 77.03\pmstd{0.16} & 99.90\%\pmstd{0.20} \\
\midrule
LGS & MXFP6 & \textbf{0.9218}\pmstd{0.0009} & \textbf{5.07}\pmstd{0.11} & \textbf{7.22}\pmstd{0.22} & 58.01\pmstd{0.50} & \textbf{77.40}\pmstd{0.13} & \textbf{75.51}\pmstd{0.21} & \textbf{71.61}\pmstd{0.19} & \textbf{82.38}\pmstd{1.05} & \textbf{90.37}\pmstd{0.66} & \textbf{75.88}\pmstd{0.16} & \textbf{98.41}\%\pmstd{0.20} \\
NVFP4 & NVFP4 & 0.9102\pmstd{0.0002} & 6.70\pmstd{0.08} & 9.17\pmstd{0.04} & \textbf{58.99}\pmstd{0.23} & 76.88\pmstd{0.54} & 74.73\pmstd{0.01} & 70.80\pmstd{0.10} & 81.52\pmstd{1.21} & 89.61\pmstd{0.45} & 75.42\pmstd{0.11} & 97.81\%\pmstd{0.14} \\
PO2(NF4) & MXFP6 & 0.9088\pmstd{0.0003} & 6.93\pmstd{0.07} & 9.28\pmstd{0.02} & 58.63\pmstd{0.28} & 76.82\pmstd{0.11} & 74.87\pmstd{0.05} & 70.95\pmstd{0.23} & 80.35\pmstd{0.28} & 89.82\pmstd{0.69} & 75.24\pmstd{0.11} & 97.57\%\pmstd{0.14} \\
MXFP4 & MXFP6 & 0.9042\pmstd{0.0004} & 7.54\pmstd{0.09} & 10.38\pmstd{0.02} & 57.82\pmstd{0.06} & 76.35\pmstd{0.49} & 75.24\pmstd{0.05} & 70.77\pmstd{0.01} & 81.39\pmstd{0.65} & 88.86\pmstd{0.46} & 75.07\pmstd{0.04} & 97.36\%\pmstd{0.06} \\
LGS-R & MXFP6 & 0.9096\pmstd{0.0001} & 6.95\pmstd{0.05} & 9.29\pmstd{0.04} & 58.68\pmstd{0.04} & 76.59\pmstd{0.22} & 74.09\pmstd{0.18} & 71.15\pmstd{0.06} & 80.71\pmstd{1.13} & 85.37\pmstd{0.42} & 74.43\pmstd{0.11} & 96.53\%\pmstd{0.14} \\
LGS-I & MXFP6 & 0.9052\pmstd{0.0004} & 7.49\pmstd{0.10} & 10.07\pmstd{0.07} & 58.85\pmstd{0.22} & 76.90\pmstd{0.13} & 74.22\pmstd{0.12} & 71.32\pmstd{0.03} & 80.22\pmstd{0.37} & 83.07\pmstd{0.62} & 74.10\pmstd{0.06} & 96.09\%\pmstd{0.08} \\
MXFP4 & MXFP4 & 0.8534\pmstd{0.0004} & 17.42\pmstd{0.15} & 23.15\pmstd{0.09} & 54.46\pmstd{0.29} & 74.85\pmstd{0.25} & 71.74\pmstd{0.29} & 67.07\pmstd{0.26} & 77.88\pmstd{1.48} & 83.55\pmstd{1.34} & 71.59\pmstd{0.43} & 92.84\%\pmstd{0.55} \\
\midrule
\multicolumn{13}{l}{\textit{RTN with Hadamard rotations}} \\
MXFP6 & MXFP6 & 0.9641\pmstd{0.0002} & 1.02\pmstd{0.02} & 1.43\pmstd{0.00} & 60.62\pmstd{0.18} & 77.62\pmstd{0.17} & 76.00\pmstd{0.06} & 72.66\pmstd{0.14} & 82.19\pmstd{0.70} & 91.18\pmstd{0.12} & 76.71\pmstd{0.09} & 99.48\%\pmstd{0.12} \\
\midrule
LGS & MXFP6 & \textbf{0.9129}\pmstd{0.0006} & \textbf{6.36}\pmstd{0.13} & 9.17\pmstd{0.21} & 61.28\pmstd{0.30} & 76.68\pmstd{0.03} & 74.62\pmstd{0.16} & \textbf{71.14}\pmstd{0.12} & 81.89\pmstd{0.49} & \textbf{90.30}\pmstd{0.15} & \textbf{75.98}\pmstd{0.08} & \textbf{98.54}\%\pmstd{0.10} \\
PO2(NF4) & MXFP6 & 0.9078\pmstd{0.0004} & 7.10\pmstd{0.11} & 9.25\pmstd{0.02} & 59.03\pmstd{0.01} & 77.08\pmstd{0.17} & 74.90\pmstd{0.03} & 70.75\pmstd{0.07} & \textbf{83.80}\pmstd{0.59} & 89.66\pmstd{0.57} & 75.87\pmstd{0.04} & 98.39\%\pmstd{0.05} \\
LGS-I & MXFP6 & 0.9125\pmstd{0.0002} & 6.41\pmstd{0.07} & \textbf{8.55}\pmstd{0.01} & 59.84\pmstd{0.14} & \textbf{77.51}\pmstd{0.30} & \textbf{75.24}\pmstd{0.07} & 71.08\pmstd{0.03} & 80.28\pmstd{0.59} & 90.25\pmstd{0.42} & 75.70\pmstd{0.06} & 98.17\%\pmstd{0.08} \\
PO2(Sp87) & MXFP6 & 0.9076\pmstd{0.0002} & 7.19\pmstd{0.05} & 10.08\pmstd{0.01} & \textbf{61.99}\pmstd{0.16} & 77.13\pmstd{0.06} & 74.41\pmstd{0.08} & 71.11\pmstd{0.12} & 80.84\pmstd{0.83} & 88.15\pmstd{0.46} & 75.60\pmstd{0.18} & 98.05\%\pmstd{0.23} \\
LGS-R & MXFP6 & \textbf{0.9129}\pmstd{0.0002} & \textbf{6.36}\pmstd{0.06} & 8.76\pmstd{0.01} & 56.34\pmstd{0.22} & 77.04\pmstd{0.14} & 74.97\pmstd{0.09} & 70.63\pmstd{0.13} & 80.47\pmstd{0.38} & 88.65\pmstd{0.80} & 74.68\pmstd{0.20} & 96.85\%\pmstd{0.26} \\
MXFP4 & MXFP6 & 0.8912\pmstd{0.0004} & 10.05\pmstd{0.11} & 13.93\pmstd{0.01} & 61.65\pmstd{0.14} & 76.37\pmstd{0.11} & 74.44\pmstd{0.07} & 70.41\pmstd{0.04} & 80.71\pmstd{1.13} & 78.82\pmstd{0.16} & 73.73\pmstd{0.22} & 95.62\%\pmstd{0.29} \\
MXFP4 & MXFP4 & 0.8627\pmstd{0.0004} & 15.86\pmstd{0.17} & 22.06\pmstd{0.01} & 60.48\pmstd{0.66} & 75.08\pmstd{0.09} & 72.36\pmstd{0.25} & 67.95\pmstd{0.14} & 79.24\pmstd{0.77} & 76.85\pmstd{2.07} & 71.99\pmstd{0.10} & 93.37\%\pmstd{0.13} \\
\bottomrule
\end{tabular}%
}
\end{table*}

\begin{table*}[p]
\centering
\providecommand{\pmstd}[1]{{\scriptsize$\pm$#1}}
\setlength{\tabcolsep}{2.5pt}
\renewcommand{\arraystretch}{1.0}
\caption{Results on \textbf{Qwen3.5-2B} with GPTQ. Method identifies the weight representation or codebook construction recipe; Act. identifies the activation format. Benchmarks: Lambada-standard (LMB), PIQA, HellaSwag 10-shot (HS10), MMLU, IFEval-Prompt (IFE-P) and GSM8K-CoT (GSM8K); Avg is their mean and Rec. is Avg divided by the BF16 Avg. KL entries are multiplied by $10^2$. Each entry is the mean over 3 seeds $\pm$ the standard deviation (BF16: 1 run). Bold indicates the best mean among the displayed $4$-bit weight methods in each panel.}
\label{tab:app-qwen3.5-2b-gptq}
\resizebox{\textwidth}{!}{%
\begin{tabular}{llccccccccccc}
\toprule
Method & Act. & EAR$\uparrow$ & KL$_{\mathrm{C4}}\downarrow$ & KL$_{\mathrm{W2}}\downarrow$ & LMB$\uparrow$ & PIQA$\uparrow$ & HS10$\uparrow$ & MMLU$\uparrow$ & IFE-P$\uparrow$ & GSM8K$\uparrow$ & Avg$\uparrow$ & Rec.$\uparrow$ \\
\midrule
\textit{BF16} & \textit{BF16} & \textit{1.0000} & \textit{0.00} & \textit{0.00} & \textit{47.60} & \textit{72.47} & \textit{62.67} & \textit{59.29} & \textit{65.80} & \textit{65.81} & \textit{62.27} & \textit{100.00\%} \\
\midrule
\multicolumn{13}{l}{\textit{GPTQ}} \\
MXFP6 & MXFP6 & 0.9595\pmstd{0.0001} & 1.08\pmstd{0.00} & 1.36\pmstd{0.00} & 47.29\pmstd{0.12} & 72.42\pmstd{0.05} & 62.33\pmstd{0.15} & 57.98\pmstd{0.22} & 63.96\pmstd{0.64} & 63.84\pmstd{1.28} & 61.30\pmstd{0.19} & 98.44\%\pmstd{0.31} \\
\midrule
LGS-R & MXFP6 & 0.9300\pmstd{0.0001} & 3.58\pmstd{0.01} & 4.57\pmstd{0.03} & \textbf{47.33}\pmstd{0.28} & 72.09\pmstd{0.42} & 61.03\pmstd{0.23} & 56.83\pmstd{0.67} & 62.35\pmstd{1.17} & \textbf{61.76}\pmstd{2.06} & \textbf{60.23}\pmstd{0.38} & \textbf{96.72}\%\pmstd{0.62} \\
LGS-I & MXFP6 & 0.9304\pmstd{0.0001} & 3.53\pmstd{0.02} & \textbf{4.49}\pmstd{0.05} & 46.39\pmstd{0.28} & \textbf{72.36}\pmstd{0.24} & 61.13\pmstd{0.22} & 54.92\pmstd{1.29} & 62.78\pmstd{2.06} & 57.27\pmstd{1.62} & 59.14\pmstd{0.50} & 94.97\%\pmstd{0.81} \\
LGS & MXFP6 & \textbf{0.9306}\pmstd{0.0001} & \textbf{3.51}\pmstd{0.01} & 4.53\pmstd{0.05} & 45.48\pmstd{0.68} & 72.03\pmstd{0.36} & \textbf{61.65}\pmstd{0.11} & 56.03\pmstd{0.49} & \textbf{62.91}\pmstd{1.94} & 54.79\pmstd{2.78} & 58.81\pmstd{0.56} & 94.44\%\pmstd{0.90} \\
PO2(NF4) & MXFP6 & 0.9274\pmstd{0.0001} & 3.86\pmstd{0.02} & 5.04\pmstd{0.22} & 46.74\pmstd{0.67} & 72.14\pmstd{0.28} & 60.90\pmstd{0.20} & 54.85\pmstd{0.74} & 59.64\pmstd{3.35} & 56.73\pmstd{2.52} & 58.50\pmstd{0.46} & 93.95\%\pmstd{0.74} \\
MXFP4 & MXFP6 & 0.9186\pmstd{0.0001} & 4.90\pmstd{0.02} & 6.30\pmstd{0.08} & 45.20\pmstd{0.77} & 72.03\pmstd{0.36} & 60.59\pmstd{0.16} & \textbf{57.11}\pmstd{0.42} & 61.49\pmstd{0.93} & 50.87\pmstd{1.77} & 57.88\pmstd{0.19} & 92.95\%\pmstd{0.30} \\
NVFP4 & NVFP4 & 0.9027\pmstd{0.0002} & 6.70\pmstd{0.03} & 8.28\pmstd{0.04} & 44.42\pmstd{0.47} & 71.35\pmstd{0.79} & 60.05\pmstd{0.03} & 51.89\pmstd{1.04} & 56.87\pmstd{0.70} & 53.47\pmstd{1.95} & 56.34\pmstd{0.24} & 90.48\%\pmstd{0.39} \\
MXFP4 & MXFP4 & 0.8319\pmstd{0.0005} & 19.95\pmstd{0.15} & 24.38\pmstd{0.65} & 36.62\pmstd{0.51} & 69.08\pmstd{0.28} & 55.97\pmstd{0.14} & 48.06\pmstd{0.59} & 47.20\pmstd{1.59} & 25.27\pmstd{1.06} & 47.03\pmstd{0.46} & 75.53\%\pmstd{0.74} \\
\midrule
\multicolumn{13}{l}{\textit{GPTQ with Hadamard rotations}} \\
MXFP6 & MXFP6 & 0.9678\pmstd{0.0001} & 0.69\pmstd{0.01} & 0.87\pmstd{0.02} & 47.33\pmstd{0.22} & 72.83\pmstd{0.22} & 62.49\pmstd{0.06} & 58.74\pmstd{0.13} & 65.80\pmstd{1.12} & 62.57\pmstd{0.18} & 61.63\pmstd{0.27} & 98.96\%\pmstd{0.43} \\
\midrule
LGS-I & MXFP6 & \textbf{0.9412}\pmstd{0.0001} & \textbf{2.56}\pmstd{0.01} & 3.32\pmstd{0.05} & 46.19\pmstd{0.51} & 72.78\pmstd{0.35} & 61.31\pmstd{0.31} & 57.27\pmstd{1.03} & 65.13\pmstd{0.38} & \textbf{60.65}\pmstd{1.59} & \textbf{60.55}\pmstd{0.43} & \textbf{97.24}\%\pmstd{0.69} \\
LGS-R & MXFP6 & 0.9410\pmstd{0.0001} & 2.58\pmstd{0.02} & \textbf{3.27}\pmstd{0.01} & \textbf{46.95}\pmstd{0.53} & 72.34\pmstd{0.31} & 60.99\pmstd{0.23} & 57.49\pmstd{0.58} & \textbf{65.25}\pmstd{1.44} & 59.82\pmstd{1.19} & 60.47\pmstd{0.56} & 97.11\%\pmstd{0.91} \\
LGS & MXFP6 & 0.9409\pmstd{0.0001} & 2.57\pmstd{0.01} & 3.29\pmstd{0.03} & 46.67\pmstd{0.82} & 72.78\pmstd{0.26} & \textbf{61.86}\pmstd{0.13} & 57.69\pmstd{0.53} & 63.52\pmstd{1.08} & 59.11\pmstd{0.57} & 60.27\pmstd{0.16} & 96.79\%\pmstd{0.26} \\
PO2(NF4) & MXFP6 & 0.9384\pmstd{0.0002} & 2.81\pmstd{0.02} & 3.67\pmstd{0.04} & 46.57\pmstd{0.20} & 72.51\pmstd{0.25} & 61.25\pmstd{0.35} & \textbf{58.54}\pmstd{0.30} & 62.60\pmstd{1.72} & 56.53\pmstd{1.59} & 59.67\pmstd{0.43} & 95.81\%\pmstd{0.69} \\
MXFP4 & MXFP6 & 0.9292\pmstd{0.0001} & 3.76\pmstd{0.02} & 4.85\pmstd{0.11} & 46.30\pmstd{0.15} & \textbf{72.85}\pmstd{0.30} & 60.71\pmstd{0.27} & 56.54\pmstd{0.64} & 63.83\pmstd{1.86} & 57.52\pmstd{2.50} & 59.62\pmstd{0.78} & 95.75\%\pmstd{1.26} \\
PO2(Sp87) & MXFP6 & 0.9373\pmstd{0.0001} & 2.92\pmstd{0.02} & 3.80\pmstd{0.12} & 46.21\pmstd{0.37} & 72.00\pmstd{0.57} & 60.82\pmstd{0.39} & 56.77\pmstd{0.16} & 61.31\pmstd{1.08} & 59.79\pmstd{1.38} & 59.48\pmstd{0.38} & 95.52\%\pmstd{0.61} \\
MXFP4 & MXFP4 & 0.8765\pmstd{0.0004} & 11.05\pmstd{0.07} & 13.77\pmstd{0.21} & 41.72\pmstd{0.15} & 71.11\pmstd{0.54} & 58.53\pmstd{0.21} & 51.00\pmstd{1.60} & 57.24\pmstd{1.98} & 45.08\pmstd{2.32} & 54.11\pmstd{0.90} & 86.90\%\pmstd{1.45} \\
\bottomrule
\end{tabular}%
}

\vspace{1.5em}

\caption{Results on \textbf{Qwen3.5-2B} with RTN; same layout as Table~\ref{tab:app-qwen3.5-2b-gptq}.}
\label{tab:app-qwen3.5-2b-rtn}
\resizebox{\textwidth}{!}{%
\begin{tabular}{llccccccccccc}
\toprule
Method & Act. & EAR$\uparrow$ & KL$_{\mathrm{C4}}\downarrow$ & KL$_{\mathrm{W2}}\downarrow$ & LMB$\uparrow$ & PIQA$\uparrow$ & HS10$\uparrow$ & MMLU$\uparrow$ & IFE-P$\uparrow$ & GSM8K$\uparrow$ & Avg$\uparrow$ & Rec.$\uparrow$ \\
\midrule
\textit{BF16} & \textit{BF16} & \textit{1.0000} & \textit{0.00} & \textit{0.00} & \textit{47.60} & \textit{72.47} & \textit{62.67} & \textit{59.29} & \textit{65.80} & \textit{65.81} & \textit{62.27} & \textit{100.00\%} \\
\midrule
\multicolumn{13}{l}{\textit{RTN}} \\
MXFP6 & MXFP6 & 0.9551\pmstd{0.0003} & 1.34\pmstd{0.01} & 1.76\pmstd{0.03} & 48.05\pmstd{0.12} & 72.89\pmstd{0.08} & 62.39\pmstd{0.04} & 57.71\pmstd{0.62} & 63.46\pmstd{1.98} & 62.50\pmstd{1.12} & 61.17\pmstd{0.50} & 98.22\%\pmstd{0.80} \\
\midrule
LGS-R & MXFP6 & 0.8989\pmstd{0.0005} & 7.44\pmstd{0.06} & 9.50\pmstd{0.22} & \textbf{47.32}\pmstd{0.06} & 72.09\pmstd{0.30} & 59.70\pmstd{0.20} & 56.22\pmstd{0.16} & 60.26\pmstd{2.50} & 56.15\pmstd{1.34} & \textbf{58.62}\pmstd{0.42} & \textbf{94.14}\%\pmstd{0.67} \\
LGS-I & MXFP6 & 0.9001\pmstd{0.0005} & 7.29\pmstd{0.06} & 9.78\pmstd{0.19} & 44.21\pmstd{0.13} & \textbf{72.34}\pmstd{0.21} & 59.89\pmstd{0.11} & 53.36\pmstd{0.71} & 60.63\pmstd{1.28} & \textbf{58.18}\pmstd{1.56} & 58.10\pmstd{0.25} & 93.30\%\pmstd{0.41} \\
LGS & MXFP6 & \textbf{0.9026}\pmstd{0.0007} & \textbf{6.77}\pmstd{0.06} & \textbf{7.96}\pmstd{0.06} & 44.97\pmstd{0.11} & 72.13\pmstd{0.13} & \textbf{60.09}\pmstd{0.16} & \textbf{56.32}\pmstd{0.25} & 60.69\pmstd{1.49} & 54.23\pmstd{1.93} & 58.07\pmstd{0.50} & 93.25\%\pmstd{0.80} \\
PO2(NF4) & MXFP6 & 0.8944\pmstd{0.0002} & 8.13\pmstd{0.02} & 9.90\pmstd{0.02} & 45.38\pmstd{0.07} & 72.23\pmstd{0.17} & 59.77\pmstd{0.05} & 54.94\pmstd{0.21} & 57.67\pmstd{0.49} & 51.40\pmstd{1.99} & 56.90\pmstd{0.41} & 91.37\%\pmstd{0.67} \\
NVFP4 & NVFP4 & 0.8864\pmstd{0.0002} & 9.20\pmstd{0.03} & 10.94\pmstd{0.04} & 43.75\pmstd{0.46} & 71.47\pmstd{0.31} & 59.46\pmstd{0.19} & 53.18\pmstd{0.84} & 57.79\pmstd{1.87} & 54.84\pmstd{0.61} & 56.75\pmstd{0.27} & 91.13\%\pmstd{0.43} \\
MXFP4 & MXFP6 & 0.8825\pmstd{0.0003} & 10.11\pmstd{0.03} & 12.17\pmstd{0.12} & 39.69\pmstd{0.11} & 71.44\pmstd{0.24} & 58.65\pmstd{0.16} & 55.11\pmstd{0.46} & \textbf{62.72}\pmstd{1.05} & 46.10\pmstd{2.84} & 55.62\pmstd{0.53} & 89.31\%\pmstd{0.86} \\
MXFP4 & MXFP4 & 0.8045\pmstd{0.0004} & 27.59\pmstd{0.10} & 32.11\pmstd{0.12} & 30.92\pmstd{0.11} & 69.31\pmstd{1.37} & 52.92\pmstd{0.25} & 45.03\pmstd{0.92} & 47.69\pmstd{0.55} & 21.68\pmstd{1.29} & 44.59\pmstd{0.23} & 71.61\%\pmstd{0.37} \\
\midrule
\multicolumn{13}{l}{\textit{RTN with Hadamard rotations}} \\
MXFP6 & MXFP6 & 0.9603\pmstd{0.0001} & 1.07\pmstd{0.01} & 1.35\pmstd{0.01} & 47.12\pmstd{0.11} & 72.40\pmstd{0.35} & 62.11\pmstd{0.09} & 58.77\pmstd{0.10} & 64.94\pmstd{0.77} & 60.53\pmstd{0.70} & 60.98\pmstd{0.29} & 97.92\%\pmstd{0.46} \\
\midrule
LGS-R & MXFP6 & \textbf{0.9031}\pmstd{0.0001} & \textbf{6.83}\pmstd{0.01} & 8.27\pmstd{0.02} & 43.26\pmstd{0.17} & \textbf{72.56}\pmstd{0.17} & 60.02\pmstd{0.02} & \textbf{57.11}\pmstd{0.23} & 62.42\pmstd{0.70} & 54.49\pmstd{0.12} & \textbf{58.31}\pmstd{0.10} & \textbf{93.64}\%\pmstd{0.15} \\
PO2(Sp87) & MXFP6 & 0.8957\pmstd{0.0004} & 7.81\pmstd{0.05} & 9.89\pmstd{0.03} & 44.25\pmstd{0.13} & 72.54\pmstd{0.19} & \textbf{60.84}\pmstd{0.05} & 54.60\pmstd{0.32} & 59.64\pmstd{2.21} & \textbf{57.04}\pmstd{0.56} & 58.15\pmstd{0.30} & 93.38\%\pmstd{0.48} \\
LGS-I & MXFP6 & 0.9025\pmstd{0.0004} & 6.86\pmstd{0.04} & \textbf{8.19}\pmstd{0.01} & 43.37\pmstd{0.25} & 72.13\pmstd{0.13} & 60.22\pmstd{0.11} & 55.06\pmstd{0.12} & 58.47\pmstd{1.82} & 55.93\pmstd{0.54} & 57.53\pmstd{0.36} & 92.38\%\pmstd{0.58} \\
LGS & MXFP6 & 0.9015\pmstd{0.0006} & 6.96\pmstd{0.06} & 8.94\pmstd{0.22} & 41.65\pmstd{0.02} & 72.42\pmstd{0.14} & 59.99\pmstd{0.21} & 55.00\pmstd{0.43} & \textbf{63.77}\pmstd{0.81} & 50.85\pmstd{1.70} & 57.28\pmstd{0.30} & 91.98\%\pmstd{0.48} \\
PO2(NF4) & MXFP6 & 0.9002\pmstd{0.0003} & 7.32\pmstd{0.04} & 9.11\pmstd{0.02} & \textbf{44.61}\pmstd{0.42} & 71.80\pmstd{0.39} & 59.64\pmstd{0.18} & 54.75\pmstd{0.18} & 59.70\pmstd{0.85} & 50.09\pmstd{1.26} & 56.77\pmstd{0.14} & 91.16\%\pmstd{0.23} \\
MXFP4 & MXFP6 & 0.8809\pmstd{0.0003} & 10.42\pmstd{0.04} & 12.71\pmstd{0.00} & 43.11\pmstd{0.01} & 72.13\pmstd{0.16} & 58.79\pmstd{0.15} & 53.93\pmstd{0.06} & 58.16\pmstd{1.41} & 48.02\pmstd{1.58} & 55.69\pmstd{0.13} & 89.43\%\pmstd{0.20} \\
MXFP4 & MXFP4 & 0.8376\pmstd{0.0003} & 19.39\pmstd{0.05} & 22.78\pmstd{0.06} & 38.72\pmstd{0.42} & 69.97\pmstd{0.47} & 55.56\pmstd{0.19} & 46.99\pmstd{0.20} & 50.09\pmstd{1.33} & 32.80\pmstd{0.57} & 49.02\pmstd{0.25} & 78.72\%\pmstd{0.40} \\
\bottomrule
\end{tabular}%
}
\end{table*}

\begin{table*}[p]
\centering
\providecommand{\pmstd}[1]{{\scriptsize$\pm$#1}}
\setlength{\tabcolsep}{2.5pt}
\renewcommand{\arraystretch}{1.0}
\caption{Results on \textbf{Qwen3.5-4B} with GPTQ. Method identifies the weight representation or codebook construction recipe; Act. identifies the activation format. Benchmarks: Lambada-standard (LMB), PIQA, HellaSwag 10-shot (HS10), MMLU, IFEval-Prompt (IFE-P) and GSM8K-CoT (GSM8K); Avg is their mean and Rec. is Avg divided by the BF16 Avg. KL entries are multiplied by $10^2$. Each entry is the mean over 3 seeds $\pm$ the standard deviation (BF16: 1 run). Bold indicates the best mean among the displayed $4$-bit weight methods in each panel.}
\label{tab:app-qwen3.5-4b-gptq}
\resizebox{\textwidth}{!}{%
\begin{tabular}{llccccccccccc}
\toprule
Method & Act. & EAR$\uparrow$ & KL$_{\mathrm{C4}}\downarrow$ & KL$_{\mathrm{W2}}\downarrow$ & LMB$\uparrow$ & PIQA$\uparrow$ & HS10$\uparrow$ & MMLU$\uparrow$ & IFE-P$\uparrow$ & GSM8K$\uparrow$ & Avg$\uparrow$ & Rec.$\uparrow$ \\
\midrule
\textit{BF16} & \textit{BF16} & \textit{1.0000} & \textit{0.00} & \textit{0.00} & \textit{58.65} & \textit{78.40} & \textit{74.83} & \textit{74.31} & \textit{80.59} & \textit{90.45} & \textit{76.20} & \textit{100.00\%} \\
\midrule
\multicolumn{13}{l}{\textit{GPTQ}} \\
MXFP6 & MXFP6 & 0.9636\pmstd{0.0001} & 0.95\pmstd{0.00} & 2.49\pmstd{0.03} & 58.15\pmstd{0.05} & 78.02\pmstd{0.29} & 74.46\pmstd{0.07} & 73.96\pmstd{0.14} & 80.71\pmstd{1.02} & 89.82\pmstd{0.64} & 75.85\pmstd{0.21} & 99.54\%\pmstd{0.27} \\
\midrule
LGS & MXFP6 & \textbf{0.9343}\pmstd{0.0002} & \textbf{3.42}\pmstd{0.01} & \textbf{6.59}\pmstd{0.20} & \textbf{58.55}\pmstd{0.71} & \textbf{77.68}\pmstd{0.42} & 73.53\pmstd{0.17} & 73.01\pmstd{0.10} & 78.74\pmstd{0.67} & \textbf{89.31}\pmstd{0.26} & \textbf{75.14}\pmstd{0.05} & \textbf{98.60}\%\pmstd{0.06} \\
LGS-R & MXFP6 & 0.9334\pmstd{0.0001} & 3.51\pmstd{0.02} & 7.03\pmstd{0.50} & 57.80\pmstd{0.24} & 77.49\pmstd{0.27} & \textbf{73.57}\pmstd{0.12} & 72.92\pmstd{0.42} & \textbf{79.24}\pmstd{1.23} & 89.11\pmstd{0.85} & 75.02\pmstd{0.32} & 98.45\%\pmstd{0.42} \\
LGS-I & MXFP6 & 0.9336\pmstd{0.0002} & 3.48\pmstd{0.02} & 7.17\pmstd{0.32} & 57.99\pmstd{0.12} & 77.55\pmstd{0.33} & 73.33\pmstd{0.18} & \textbf{73.13}\pmstd{0.20} & 77.57\pmstd{0.59} & 88.20\pmstd{0.77} & 74.63\pmstd{0.17} & 97.93\%\pmstd{0.23} \\
PO2(NF4) & MXFP6 & 0.9314\pmstd{0.0003} & 3.75\pmstd{0.04} & 7.61\pmstd{0.72} & 57.53\pmstd{0.94} & 77.29\pmstd{0.36} & 73.53\pmstd{0.13} & 72.86\pmstd{0.54} & 77.94\pmstd{2.04} & 88.40\pmstd{0.92} & 74.59\pmstd{0.39} & 97.89\%\pmstd{0.51} \\
MXFP4 & MXFP6 & 0.9224\pmstd{0.0007} & 4.83\pmstd{0.07} & 8.84\pmstd{0.19} & 57.09\pmstd{0.49} & 77.37\pmstd{0.14} & 73.11\pmstd{0.29} & 72.38\pmstd{0.14} & 77.45\pmstd{1.51} & 87.92\pmstd{0.74} & 74.22\pmstd{0.32} & 97.39\%\pmstd{0.42} \\
NVFP4 & NVFP4 & 0.9123\pmstd{0.0002} & 5.80\pmstd{0.00} & 9.86\pmstd{0.07} & 55.81\pmstd{0.45} & 76.62\pmstd{0.65} & 72.80\pmstd{0.30} & 71.93\pmstd{0.30} & 76.89\pmstd{2.31} & 86.93\pmstd{0.49} & 73.50\pmstd{0.60} & 96.45\%\pmstd{0.78} \\
MXFP4 & MXFP4 & 0.8553\pmstd{0.0003} & 15.31\pmstd{0.04} & 22.26\pmstd{0.22} & 53.20\pmstd{0.59} & 75.10\pmstd{0.17} & 69.47\pmstd{0.20} & 67.92\pmstd{0.57} & 71.47\pmstd{0.28} & 78.67\pmstd{0.49} & 69.31\pmstd{0.16} & 90.95\%\pmstd{0.20} \\
\midrule
\multicolumn{13}{l}{\textit{GPTQ with Hadamard rotations}} \\
MXFP6 & MXFP6 & 0.9708\pmstd{0.0000} & 0.62\pmstd{0.01} & 1.62\pmstd{0.04} & 57.93\pmstd{0.19} & 78.20\pmstd{0.23} & 74.86\pmstd{0.12} & 74.20\pmstd{0.04} & 80.47\pmstd{0.28} & 90.14\pmstd{0.38} & 75.97\pmstd{0.08} & 99.69\%\pmstd{0.10} \\
\midrule
LGS-I & MXFP6 & \textbf{0.9455}\pmstd{0.0001} & \textbf{2.41}\pmstd{0.01} & 4.76\pmstd{0.13} & 58.11\pmstd{0.29} & 77.58\pmstd{0.30} & 73.82\pmstd{0.02} & \textbf{73.29}\pmstd{0.30} & 79.05\pmstd{0.56} & 89.08\pmstd{1.32} & \textbf{75.16}\pmstd{0.10} & \textbf{98.62}\%\pmstd{0.13} \\
LGS & MXFP6 & 0.9454\pmstd{0.0001} & \textbf{2.41}\pmstd{0.01} & \textbf{4.68}\pmstd{0.04} & \textbf{58.22}\pmstd{0.12} & 77.44\pmstd{0.40} & 73.90\pmstd{0.26} & 73.07\pmstd{0.46} & \textbf{79.30}\pmstd{1.40} & 87.92\pmstd{1.09} & 74.97\pmstd{0.37} & 98.39\%\pmstd{0.48} \\
LGS-R & MXFP6 & 0.9454\pmstd{0.0001} & 2.42\pmstd{0.01} & 5.37\pmstd{0.41} & 57.45\pmstd{0.39} & 77.53\pmstd{0.30} & \textbf{74.00}\pmstd{0.03} & 72.75\pmstd{0.29} & 78.37\pmstd{1.12} & 89.46\pmstd{0.57} & 74.93\pmstd{0.19} & 98.32\%\pmstd{0.25} \\
PO2(NF4) & MXFP6 & 0.9431\pmstd{0.0001} & 2.63\pmstd{0.02} & 5.08\pmstd{0.13} & 57.60\pmstd{0.70} & \textbf{77.77}\pmstd{0.11} & 73.91\pmstd{0.10} & \textbf{73.29}\pmstd{0.29} & 77.26\pmstd{0.81} & 88.91\pmstd{0.49} & 74.79\pmstd{0.21} & 98.14\%\pmstd{0.27} \\
MXFP4 & MXFP6 & 0.9344\pmstd{0.0001} & 3.54\pmstd{0.01} & 6.98\pmstd{0.29} & 58.06\pmstd{0.98} & 77.44\pmstd{0.16} & 73.53\pmstd{0.10} & 73.14\pmstd{0.11} & 78.93\pmstd{0.98} & 87.59\pmstd{1.68} & 74.78\pmstd{0.07} & 98.13\%\pmstd{0.09} \\
PO2(Sp87) & MXFP6 & 0.9420\pmstd{0.0001} & 2.73\pmstd{0.02} & 5.12\pmstd{0.14} & 57.62\pmstd{1.20} & 77.58\pmstd{0.28} & 73.79\pmstd{0.20} & 71.70\pmstd{0.51} & 77.88\pmstd{0.75} & \textbf{89.87}\pmstd{0.27} & 74.74\pmstd{0.25} & 98.08\%\pmstd{0.33} \\
MXFP4 & MXFP4 & 0.8911\pmstd{0.0002} & 9.16\pmstd{0.02} & 14.70\pmstd{0.10} & 55.85\pmstd{0.45} & 75.99\pmstd{0.50} & 71.59\pmstd{0.06} & 70.44\pmstd{0.38} & 73.69\pmstd{0.91} & 84.51\pmstd{1.27} & 72.01\pmstd{0.40} & 94.50\%\pmstd{0.52} \\
\bottomrule
\end{tabular}%
}

\vspace{1.5em}

\caption{Results on \textbf{Qwen3.5-4B} with RTN; same layout as Table~\ref{tab:app-qwen3.5-4b-gptq}.}
\label{tab:app-qwen3.5-4b-rtn}
\resizebox{\textwidth}{!}{%
\begin{tabular}{llccccccccccc}
\toprule
Method & Act. & EAR$\uparrow$ & KL$_{\mathrm{C4}}\downarrow$ & KL$_{\mathrm{W2}}\downarrow$ & LMB$\uparrow$ & PIQA$\uparrow$ & HS10$\uparrow$ & MMLU$\uparrow$ & IFE-P$\uparrow$ & GSM8K$\uparrow$ & Avg$\uparrow$ & Rec.$\uparrow$ \\
\midrule
\textit{BF16} & \textit{BF16} & \textit{1.0000} & \textit{0.00} & \textit{0.00} & \textit{58.65} & \textit{78.40} & \textit{74.83} & \textit{74.31} & \textit{80.59} & \textit{90.45} & \textit{76.20} & \textit{100.00\%} \\
\midrule
\multicolumn{13}{l}{\textit{RTN}} \\
MXFP6 & MXFP6 & 0.9616\pmstd{0.0001} & 1.06\pmstd{0.01} & 2.56\pmstd{0.04} & 57.60\pmstd{0.22} & 78.20\pmstd{0.08} & 74.61\pmstd{0.13} & 73.94\pmstd{0.15} & 79.54\pmstd{0.38} & 89.69\pmstd{0.42} & 75.60\pmstd{0.18} & 99.21\%\pmstd{0.23} \\
\midrule
LGS & MXFP6 & \textbf{0.9229}\pmstd{0.0002} & \textbf{4.58}\pmstd{0.02} & \textbf{8.29}\pmstd{0.05} & 56.71\pmstd{0.28} & \textbf{78.11}\pmstd{0.38} & \textbf{73.75}\pmstd{0.18} & \textbf{73.41}\pmstd{0.14} & 78.19\pmstd{0.98} & \textbf{89.54}\pmstd{0.76} & \textbf{74.95}\pmstd{0.18} & \textbf{98.36}\%\pmstd{0.24} \\
PO2(NF4) & MXFP6 & 0.9149\pmstd{0.0003} & 5.66\pmstd{0.02} & 9.77\pmstd{0.10} & \textbf{57.71}\pmstd{0.11} & 77.35\pmstd{0.25} & 73.49\pmstd{0.03} & 72.76\pmstd{0.16} & 77.76\pmstd{1.05} & 88.48\pmstd{0.20} & 74.59\pmstd{0.16} & 97.88\%\pmstd{0.21} \\
LGS-I & MXFP6 & 0.9203\pmstd{0.0002} & 4.94\pmstd{0.00} & 8.87\pmstd{0.04} & 56.84\pmstd{0.06} & 77.04\pmstd{0.29} & 73.69\pmstd{0.06} & 72.49\pmstd{0.23} & \textbf{78.25}\pmstd{1.23} & 87.95\pmstd{0.33} & 74.38\pmstd{0.25} & 97.60\%\pmstd{0.33} \\
LGS-R & MXFP6 & 0.9194\pmstd{0.0001} & 5.12\pmstd{0.04} & 9.89\pmstd{0.23} & 56.50\pmstd{0.01} & 76.88\pmstd{0.20} & 73.22\pmstd{0.16} & 72.86\pmstd{0.06} & 77.26\pmstd{0.81} & 88.83\pmstd{0.42} & 74.26\pmstd{0.16} & 97.45\%\pmstd{0.20} \\
MXFP4 & MXFP6 & 0.9088\pmstd{0.0001} & 6.53\pmstd{0.01} & 11.09\pmstd{0.05} & 55.06\pmstd{0.49} & 77.37\pmstd{0.16} & 73.12\pmstd{0.10} & 72.00\pmstd{0.10} & 76.09\pmstd{0.83} & 87.79\pmstd{0.57} & 73.57\pmstd{0.28} & 96.55\%\pmstd{0.37} \\
NVFP4 & NVFP4 & 0.9049\pmstd{0.0003} & 6.82\pmstd{0.03} & 11.99\pmstd{0.07} & 55.37\pmstd{0.50} & 76.17\pmstd{0.33} & 72.75\pmstd{0.02} & 71.48\pmstd{0.20} & 76.22\pmstd{0.65} & 86.05\pmstd{1.07} & 73.01\pmstd{0.22} & 95.80\%\pmstd{0.28} \\
MXFP4 & MXFP4 & 0.8468\pmstd{0.0005} & 17.29\pmstd{0.08} & 24.89\pmstd{0.02} & 50.46\pmstd{0.19} & 75.43\pmstd{0.33} & 69.16\pmstd{0.30} & 67.09\pmstd{0.18} & 70.79\pmstd{1.76} & 78.82\pmstd{0.38} & 68.62\pmstd{0.22} & 90.05\%\pmstd{0.29} \\
\midrule
\multicolumn{13}{l}{\textit{RTN with Hadamard rotations}} \\
MXFP6 & MXFP6 & 0.9664\pmstd{0.0001} & 0.83\pmstd{0.01} & 2.18\pmstd{0.04} & 58.39\pmstd{0.22} & 78.04\pmstd{0.14} & 74.60\pmstd{0.04} & 74.08\pmstd{0.11} & 79.42\pmstd{0.77} & 89.94\pmstd{0.34} & 75.75\pmstd{0.21} & 99.40\%\pmstd{0.27} \\
\midrule
LGS & MXFP6 & 0.9235\pmstd{0.0003} & 4.61\pmstd{0.03} & \textbf{8.24}\pmstd{0.03} & \textbf{57.85}\pmstd{0.22} & 77.78\pmstd{0.06} & 73.61\pmstd{0.03} & \textbf{73.23}\pmstd{0.22} & 77.39\pmstd{0.11} & 88.91\pmstd{1.02} & \textbf{74.79}\pmstd{0.15} & \textbf{98.15}\%\pmstd{0.20} \\
LGS-I & MXFP6 & 0.9234\pmstd{0.0001} & \textbf{4.59}\pmstd{0.00} & 8.46\pmstd{0.03} & 55.97\pmstd{0.25} & \textbf{77.87}\pmstd{0.11} & 73.90\pmstd{0.06} & 72.87\pmstd{0.20} & 78.19\pmstd{1.33} & 89.06\pmstd{0.64} & 74.64\pmstd{0.34} & 97.95\%\pmstd{0.45} \\
LGS-R & MXFP6 & \textbf{0.9236}\pmstd{0.0001} & 4.60\pmstd{0.01} & 8.35\pmstd{0.05} & 55.68\pmstd{0.03} & 77.13\pmstd{0.08} & \textbf{74.07}\pmstd{0.17} & 72.01\pmstd{0.14} & \textbf{79.05}\pmstd{0.56} & \textbf{89.18}\pmstd{0.12} & 74.52\pmstd{0.09} & 97.79\%\pmstd{0.11} \\
PO2(NF4) & MXFP6 & 0.9194\pmstd{0.0002} & 5.11\pmstd{0.02} & 9.06\pmstd{0.02} & 57.13\pmstd{0.05} & 77.82\pmstd{0.26} & 72.83\pmstd{0.06} & 72.58\pmstd{0.10} & 76.52\pmstd{0.74} & 87.59\pmstd{0.27} & 74.08\pmstd{0.19} & 97.21\%\pmstd{0.25} \\
PO2(Sp87) & MXFP6 & 0.9177\pmstd{0.0004} & 5.36\pmstd{0.03} & 9.87\pmstd{0.03} & 55.32\pmstd{0.13} & 77.35\pmstd{0.14} & 73.37\pmstd{0.08} & 71.32\pmstd{0.09} & 76.34\pmstd{1.95} & 88.22\pmstd{0.36} & 73.65\pmstd{0.27} & 96.65\%\pmstd{0.36} \\
MXFP4 & MXFP6 & 0.9047\pmstd{0.0003} & 7.24\pmstd{0.03} & 16.62\pmstd{0.07} & 55.41\pmstd{0.06} & 76.33\pmstd{0.20} & 72.25\pmstd{0.04} & 72.32\pmstd{0.21} & 76.83\pmstd{0.87} & 86.99\pmstd{0.74} & 73.35\pmstd{0.12} & 96.26\%\pmstd{0.15} \\
MXFP4 & MXFP4 & 0.8678\pmstd{0.0004} & 13.63\pmstd{0.07} & 25.94\pmstd{0.17} & 52.68\pmstd{0.31} & 75.17\pmstd{0.53} & 70.19\pmstd{0.19} & 69.28\pmstd{0.12} & 71.16\pmstd{1.03} & 81.63\pmstd{1.36} & 70.02\pmstd{0.03} & 91.88\%\pmstd{0.04} \\
\bottomrule
\end{tabular}%
}
\end{table*}

\begin{table*}[p]
\centering
\providecommand{\pmstd}[1]{{\scriptsize$\pm$#1}}
\setlength{\tabcolsep}{2.5pt}
\renewcommand{\arraystretch}{1.0}
\caption{Results on \textbf{Qwen3.5-9B} with GPTQ. Method identifies the weight representation or codebook construction recipe; Act. identifies the activation format. Benchmarks: Lambada-standard (LMB), PIQA, HellaSwag 10-shot (HS10), MMLU, IFEval-Prompt (IFE-P) and GSM8K-CoT (GSM8K); Avg is their mean and Rec. is Avg divided by the BF16 Avg. KL entries are multiplied by $10^2$. Each entry is the mean over 3 seeds $\pm$ the standard deviation (BF16: 1 run). Bold indicates the best mean among the displayed $4$-bit weight methods in each panel.}
\label{tab:app-qwen3.5-9b-gptq}
\resizebox{\textwidth}{!}{%
\begin{tabular}{llccccccccccc}
\toprule
Method & Act. & EAR$\uparrow$ & KL$_{\mathrm{C4}}\downarrow$ & KL$_{\mathrm{W2}}\downarrow$ & LMB$\uparrow$ & PIQA$\uparrow$ & HS10$\uparrow$ & MMLU$\uparrow$ & IFE-P$\uparrow$ & GSM8K$\uparrow$ & Avg$\uparrow$ & Rec.$\uparrow$ \\
\midrule
\textit{BF16} & \textit{BF16} & \textit{1.0000} & \textit{0.00} & \textit{0.00} & \textit{63.19} & \textit{80.09} & \textit{78.70} & \textit{78.74} & \textit{84.10} & \textit{92.04} & \textit{79.48} & \textit{100.00\%} \\
\midrule
\multicolumn{13}{l}{\textit{GPTQ}} \\
MXFP6 & MXFP6 & 0.9672\pmstd{0.0000} & 0.77\pmstd{0.01} & 4.21\pmstd{0.06} & 62.77\pmstd{0.47} & 80.40\pmstd{0.06} & 78.45\pmstd{0.06} & 78.45\pmstd{0.13} & 82.01\pmstd{0.47} & 92.87\pmstd{0.13} & 79.16\pmstd{0.16} & 99.60\%\pmstd{0.20} \\
\midrule
LGS-R & MXFP6 & 0.9470\pmstd{0.0001} & 2.26\pmstd{0.02} & \textbf{7.62}\pmstd{0.14} & 63.15\pmstd{0.37} & \textbf{80.11}\pmstd{0.26} & 78.01\pmstd{0.19} & \textbf{77.82}\pmstd{0.03} & \textbf{82.93}\pmstd{1.66} & 91.94\pmstd{0.88} & \textbf{78.99}\pmstd{0.32} & \textbf{99.39}\%\pmstd{0.41} \\
LGS & MXFP6 & \textbf{0.9474}\pmstd{0.0000} & 2.23\pmstd{0.01} & 7.86\pmstd{0.19} & 62.84\pmstd{0.03} & 79.82\pmstd{0.05} & 78.14\pmstd{0.11} & 77.45\pmstd{0.08} & 82.81\pmstd{1.28} & 92.27\pmstd{0.27} & 78.89\pmstd{0.18} & 99.26\%\pmstd{0.23} \\
MXFP4 & MXFP6 & 0.9386\pmstd{0.0001} & 3.09\pmstd{0.03} & 10.02\pmstd{0.24} & \textbf{63.94}\pmstd{0.57} & 80.01\pmstd{0.46} & \textbf{78.22}\pmstd{0.27} & 76.80\pmstd{0.32} & 81.39\pmstd{1.13} & \textbf{92.75}\pmstd{0.39} & 78.85\pmstd{0.25} & 99.22\%\pmstd{0.32} \\
LGS-I & MXFP6 & 0.9473\pmstd{0.0001} & \textbf{2.22}\pmstd{0.02} & 8.53\pmstd{0.33} & 62.69\pmstd{0.11} & 80.09\pmstd{0.14} & 78.15\pmstd{0.13} & 77.61\pmstd{0.17} & 82.01\pmstd{0.75} & 92.47\pmstd{0.24} & 78.84\pmstd{0.14} & 99.19\%\pmstd{0.18} \\
PO2(NF4) & MXFP6 & 0.9454\pmstd{0.0001} & 2.41\pmstd{0.02} & 8.18\pmstd{0.16} & 63.01\pmstd{0.34} & 79.91\pmstd{0.27} & 77.71\pmstd{0.11} & 77.52\pmstd{0.21} & 82.01\pmstd{0.95} & 91.15\pmstd{0.65} & 78.55\pmstd{0.34} & 98.84\%\pmstd{0.43} \\
NVFP4 & NVFP4 & 0.9292\pmstd{0.0004} & 3.90\pmstd{0.04} & 11.82\pmstd{0.51} & 61.98\pmstd{0.30} & 79.71\pmstd{0.29} & 77.93\pmstd{0.06} & 77.28\pmstd{0.28} & 81.82\pmstd{0.28} & 90.93\pmstd{0.46} & 78.27\pmstd{0.21} & 98.49\%\pmstd{0.26} \\
MXFP4 & MXFP4 & 0.8769\pmstd{0.0000} & 11.43\pmstd{0.05} & 24.43\pmstd{0.12} & 59.76\pmstd{0.34} & 78.67\pmstd{0.16} & 75.94\pmstd{0.04} & 73.63\pmstd{0.23} & 77.02\pmstd{1.99} & 87.16\pmstd{1.05} & 75.36\pmstd{0.33} & 94.83\%\pmstd{0.41} \\
\midrule
\multicolumn{13}{l}{\textit{GPTQ with Hadamard rotations}} \\
MXFP6 & MXFP6 & 0.9742\pmstd{0.0000} & 0.49\pmstd{0.00} & 2.81\pmstd{0.10} & 63.22\pmstd{0.17} & 79.92\pmstd{0.20} & 78.48\pmstd{0.03} & 78.39\pmstd{0.12} & 82.50\pmstd{1.05} & 92.57\pmstd{0.30} & 79.18\pmstd{0.19} & 99.63\%\pmstd{0.24} \\
\midrule
PO2(NF4) & MXFP6 & 0.9530\pmstd{0.0001} & 1.82\pmstd{0.01} & 6.11\pmstd{0.15} & 63.02\pmstd{0.29} & 80.00\pmstd{0.06} & \textbf{78.08}\pmstd{0.33} & 78.11\pmstd{0.10} & \textbf{83.86}\pmstd{0.65} & 92.29\pmstd{1.03} & \textbf{79.23}\pmstd{0.28} & \textbf{99.69}\%\pmstd{0.35} \\
LGS & MXFP6 & \textbf{0.9549}\pmstd{0.0001} & \textbf{1.68}\pmstd{0.02} & \textbf{5.91}\pmstd{0.11} & \textbf{63.81}\pmstd{0.25} & 79.80\pmstd{0.44} & 78.03\pmstd{0.05} & 77.64\pmstd{0.02} & 83.30\pmstd{0.70} & 91.74\pmstd{0.42} & 79.05\pmstd{0.14} & 99.47\%\pmstd{0.18} \\
PO2(Sp87) & MXFP6 & 0.9525\pmstd{0.0001} & 1.87\pmstd{0.02} & 6.41\pmstd{0.21} & 63.17\pmstd{0.08} & \textbf{80.23}\pmstd{0.19} & 77.94\pmstd{0.20} & 77.88\pmstd{0.48} & 82.50\pmstd{1.68} & 92.27\pmstd{0.79} & 79.00\pmstd{0.26} & 99.40\%\pmstd{0.32} \\
LGS-I & MXFP6 & 0.9548\pmstd{0.0001} & \textbf{1.68}\pmstd{0.02} & 6.18\pmstd{0.41} & 63.41\pmstd{0.12} & \textbf{80.23}\pmstd{0.17} & 78.03\pmstd{0.10} & \textbf{78.16}\pmstd{0.25} & 81.27\pmstd{1.59} & 91.96\pmstd{0.26} & 78.84\pmstd{0.27} & 99.20\%\pmstd{0.34} \\
LGS-R & MXFP6 & 0.9545\pmstd{0.0001} & 1.70\pmstd{0.02} & 5.92\pmstd{0.21} & 63.63\pmstd{0.20} & 79.83\pmstd{0.25} & 77.88\pmstd{0.17} & 77.52\pmstd{0.16} & 81.58\pmstd{0.87} & \textbf{92.60}\pmstd{0.37} & 78.84\pmstd{0.27} & 99.20\%\pmstd{0.35} \\
MXFP4 & MXFP6 & 0.9457\pmstd{0.0002} & 2.48\pmstd{0.03} & 8.00\pmstd{0.14} & 63.15\pmstd{0.35} & 79.92\pmstd{0.25} & 77.84\pmstd{0.12} & 77.56\pmstd{0.19} & 82.81\pmstd{1.51} & 91.51\pmstd{0.57} & 78.80\pmstd{0.30} & 99.15\%\pmstd{0.38} \\
MXFP4 & MXFP4 & 0.9003\pmstd{0.0000} & 7.93\pmstd{0.04} & 19.44\pmstd{0.25} & 60.96\pmstd{0.18} & 78.91\pmstd{0.47} & 76.08\pmstd{0.20} & 74.27\pmstd{0.67} & 80.59\pmstd{0.92} & 89.56\pmstd{0.39} & 76.73\pmstd{0.06} & 96.54\%\pmstd{0.08} \\
\bottomrule
\end{tabular}%
}

\vspace{1.5em}

\caption{Results on \textbf{Qwen3.5-9B} with RTN; same layout as Table~\ref{tab:app-qwen3.5-9b-gptq}.}
\label{tab:app-qwen3.5-9b-rtn}
\resizebox{\textwidth}{!}{%
\begin{tabular}{llccccccccccc}
\toprule
Method & Act. & EAR$\uparrow$ & KL$_{\mathrm{C4}}\downarrow$ & KL$_{\mathrm{W2}}\downarrow$ & LMB$\uparrow$ & PIQA$\uparrow$ & HS10$\uparrow$ & MMLU$\uparrow$ & IFE-P$\uparrow$ & GSM8K$\uparrow$ & Avg$\uparrow$ & Rec.$\uparrow$ \\
\midrule
\textit{BF16} & \textit{BF16} & \textit{1.0000} & \textit{0.00} & \textit{0.00} & \textit{63.19} & \textit{80.09} & \textit{78.70} & \textit{78.74} & \textit{84.10} & \textit{92.04} & \textit{79.48} & \textit{100.00\%} \\
\midrule
\multicolumn{13}{l}{\textit{RTN}} \\
MXFP6 & MXFP6 & 0.9637\pmstd{0.0001} & 0.95\pmstd{0.01} & 5.15\pmstd{0.31} & 62.73\pmstd{0.37} & 80.23\pmstd{0.42} & 78.62\pmstd{0.07} & 78.19\pmstd{0.06} & 83.30\pmstd{0.56} & 92.54\pmstd{0.44} & 79.27\pmstd{0.18} & 99.74\%\pmstd{0.22} \\
\midrule
LGS & MXFP6 & \textbf{0.9284}\pmstd{0.0002} & \textbf{4.04}\pmstd{0.04} & \textbf{12.27}\pmstd{0.66} & 62.55\pmstd{0.07} & 79.65\pmstd{0.24} & 77.21\pmstd{0.30} & \textbf{77.18}\pmstd{0.15} & \textbf{84.04}\pmstd{1.08} & \textbf{91.71}\pmstd{0.63} & \textbf{78.72}\pmstd{0.18} & \textbf{99.05}\%\pmstd{0.23} \\
LGS-R & MXFP6 & 0.9140\pmstd{0.0001} & 5.95\pmstd{0.05} & 18.78\pmstd{0.20} & 62.43\pmstd{0.47} & \textbf{80.32}\pmstd{0.17} & 75.39\pmstd{0.03} & 76.39\pmstd{0.04} & 82.32\pmstd{0.87} & 90.88\pmstd{0.58} & 77.95\pmstd{0.29} & 98.08\%\pmstd{0.37} \\
NVFP4 & NVFP4 & 0.9164\pmstd{0.0001} & 5.43\pmstd{0.02} & 14.41\pmstd{0.11} & 61.32\pmstd{0.06} & 79.71\pmstd{0.44} & 77.08\pmstd{0.14} & 76.74\pmstd{0.31} & 81.02\pmstd{0.28} & 90.42\pmstd{0.55} & 77.72\pmstd{0.22} & 97.78\%\pmstd{0.28} \\
PO2(NF4) & MXFP6 & 0.9165\pmstd{0.0001} & 5.53\pmstd{0.04} & 15.10\pmstd{0.11} & \textbf{62.59}\pmstd{0.25} & 79.47\pmstd{0.21} & \textbf{77.27}\pmstd{0.14} & 76.26\pmstd{0.23} & 80.59\pmstd{1.88} & 89.36\pmstd{0.19} & 77.59\pmstd{0.31} & 97.63\%\pmstd{0.39} \\
LGS-I & MXFP6 & 0.9150\pmstd{0.0003} & 5.73\pmstd{0.05} & 14.81\pmstd{0.06} & 60.17\pmstd{0.31} & 79.85\pmstd{0.54} & 76.82\pmstd{0.15} & 76.11\pmstd{0.13} & 81.82\pmstd{0.38} & 90.30\pmstd{0.30} & 77.51\pmstd{0.10} & 97.53\%\pmstd{0.13} \\
MXFP4 & MXFP6 & 0.9123\pmstd{0.0002} & 6.16\pmstd{0.08} & 16.63\pmstd{0.10} & 61.16\pmstd{0.11} & 79.33\pmstd{0.09} & 76.91\pmstd{0.10} & 76.49\pmstd{0.27} & 80.47\pmstd{1.72} & 90.57\pmstd{0.74} & 77.49\pmstd{0.16} & 97.50\%\pmstd{0.20} \\
MXFP4 & MXFP4 & 0.8630\pmstd{0.0001} & 14.25\pmstd{0.04} & 28.87\pmstd{0.52} & 56.63\pmstd{0.45} & 77.98\pmstd{0.11} & 74.47\pmstd{0.33} & 72.27\pmstd{0.24} & 76.89\pmstd{1.85} & 85.06\pmstd{0.50} & 73.89\pmstd{0.25} & 92.97\%\pmstd{0.32} \\
\midrule
\multicolumn{13}{l}{\textit{RTN with Hadamard rotations}} \\
MXFP6 & MXFP6 & 0.9679\pmstd{0.0001} & 0.76\pmstd{0.01} & 4.51\pmstd{0.02} & 62.68\pmstd{0.15} & 79.91\pmstd{0.03} & 78.28\pmstd{0.17} & 78.34\pmstd{0.12} & 83.06\pmstd{0.43} & 92.29\pmstd{0.53} & 79.09\pmstd{0.03} & 99.51\%\pmstd{0.04} \\
\midrule
LGS & MXFP6 & 0.9226\pmstd{0.0001} & 4.74\pmstd{0.04} & 16.55\pmstd{1.26} & \textbf{63.08}\pmstd{0.02} & 79.76\pmstd{0.14} & 76.87\pmstd{0.20} & 76.86\pmstd{0.18} & 82.81\pmstd{0.81} & \textbf{91.05}\pmstd{0.83} & \textbf{78.41}\pmstd{0.20} & \textbf{98.65}\%\pmstd{0.25} \\
PO2(NF4) & MXFP6 & 0.9216\pmstd{0.0001} & 4.89\pmstd{0.03} & 13.86\pmstd{0.02} & 62.13\pmstd{0.32} & 79.58\pmstd{0.08} & 76.25\pmstd{0.05} & 77.06\pmstd{0.04} & \textbf{83.36}\pmstd{0.92} & 90.95\pmstd{0.81} & 78.22\pmstd{0.33} & 98.42\%\pmstd{0.42} \\
MXFP4 & MXFP6 & 0.9064\pmstd{0.0001} & 7.03\pmstd{0.05} & 17.21\pmstd{0.08} & 60.85\pmstd{0.23} & 79.94\pmstd{0.11} & \textbf{77.87}\pmstd{0.08} & 76.21\pmstd{0.11} & 81.15\pmstd{1.44} & 90.17\pmstd{0.52} & 77.70\pmstd{0.32} & 97.76\%\pmstd{0.40} \\
PO2(Sp87) & MXFP6 & 0.9187\pmstd{0.0001} & 5.28\pmstd{0.03} & 15.59\pmstd{0.05} & 61.10\pmstd{0.14} & 79.83\pmstd{0.16} & 76.33\pmstd{0.07} & 76.15\pmstd{0.17} & 81.95\pmstd{0.95} & 90.45\pmstd{0.23} & 77.63\pmstd{0.16} & 97.68\%\pmstd{0.20} \\
LGS-R & MXFP6 & 0.9218\pmstd{0.0002} & 4.88\pmstd{0.04} & \textbf{13.56}\pmstd{0.02} & 61.57\pmstd{0.14} & 79.78\pmstd{0.26} & 77.74\pmstd{0.07} & 76.10\pmstd{0.07} & 79.42\pmstd{1.54} & 89.79\pmstd{0.64} & 77.40\pmstd{0.27} & 97.39\%\pmstd{0.34} \\
LGS-I & MXFP6 & \textbf{0.9241}\pmstd{0.0001} & \textbf{4.58}\pmstd{0.03} & 14.39\pmstd{0.09} & 59.93\pmstd{0.04} & \textbf{80.01}\pmstd{0.08} & 75.84\pmstd{0.03} & \textbf{77.09}\pmstd{0.11} & 80.65\pmstd{1.20} & 89.79\pmstd{0.53} & 77.22\pmstd{0.28} & 97.16\%\pmstd{0.35} \\
MXFP4 & MXFP4 & 0.8699\pmstd{0.0000} & 13.50\pmstd{0.04} & 27.20\pmstd{0.06} & 58.12\pmstd{0.47} & 78.85\pmstd{0.14} & 75.24\pmstd{0.25} & 72.77\pmstd{0.24} & 78.74\pmstd{1.48} & 87.06\pmstd{0.29} & 75.13\pmstd{0.15} & 94.53\%\pmstd{0.19} \\
\bottomrule
\end{tabular}%
}
\end{table*}

\begin{table*}[p]
\centering
\providecommand{\pmstd}[1]{{\scriptsize$\pm$#1}}
\setlength{\tabcolsep}{2.5pt}
\renewcommand{\arraystretch}{1.0}
\caption{Results on \textbf{Qwen3.5-27B} with GPTQ. Method identifies the weight representation or codebook construction recipe; Act. identifies the activation format. Benchmarks: Lambada-standard (LMB), PIQA, HellaSwag 10-shot (HS10), MMLU, IFEval-Prompt (IFE-P) and GSM8K-CoT (GSM8K); Avg is their mean and Rec. is Avg divided by the BF16 Avg. KL entries are multiplied by $10^2$. Each entry is the mean over 3 seeds $\pm$ the standard deviation (BF16: 1 run). Bold indicates the best mean among the displayed $4$-bit weight methods in each panel.}
\label{tab:app-qwen3.5-27b-gptq}
\resizebox{\textwidth}{!}{%
\begin{tabular}{llccccccccccc}
\toprule
Method & Act. & EAR$\uparrow$ & KL$_{\mathrm{C4}}\downarrow$ & KL$_{\mathrm{W2}}\downarrow$ & LMB$\uparrow$ & PIQA$\uparrow$ & HS10$\uparrow$ & MMLU$\uparrow$ & IFE-P$\uparrow$ & GSM8K$\uparrow$ & Avg$\uparrow$ & Rec.$\uparrow$ \\
\midrule
\textit{BF16} & \textit{BF16} & \textit{1.0000} & \textit{0.00} & \textit{0.00} & \textit{71.34} & \textit{82.21} & \textit{79.60} & \textit{84.50} & \textit{88.72} & \textit{95.45} & \textit{83.64} & \textit{100.00\%} \\
\midrule
\multicolumn{13}{l}{\textit{GPTQ}} \\
MXFP6 & MXFP6 & 0.9736\pmstd{0.0001} & 0.51\pmstd{0.01} & 4.26\pmstd{0.05} & 71.38\pmstd{0.02} & 82.26\pmstd{0.19} & 79.75\pmstd{0.23} & 84.61\pmstd{0.08} & 87.12\pmstd{0.21} & 95.86\pmstd{0.34} & 83.50\pmstd{0.05} & 99.84\%\pmstd{0.06} \\
\midrule
LGS-I & MXFP6 & \textbf{0.9588}\pmstd{0.0003} & \textbf{1.44}\pmstd{0.05} & 7.05\pmstd{0.12} & 71.76\pmstd{0.32} & 82.15\pmstd{0.05} & \textbf{80.17}\pmstd{0.09} & \textbf{84.83}\pmstd{0.03} & 87.06\pmstd{0.32} & \textbf{96.03}\pmstd{0.31} & \textbf{83.67}\pmstd{0.06} & \textbf{100.04}\%\pmstd{0.07} \\
PO2(NF4) & MXFP6 & 0.9571\pmstd{0.0003} & 1.56\pmstd{0.05} & 7.24\pmstd{0.07} & 72.07\pmstd{0.18} & 82.43\pmstd{0.14} & 79.86\pmstd{0.14} & 84.59\pmstd{0.11} & 86.63\pmstd{0.59} & 95.68\pmstd{0.35} & 83.54\pmstd{0.13} & 99.89\%\pmstd{0.15} \\
LGS-R & MXFP6 & 0.9585\pmstd{0.0003} & 1.45\pmstd{0.05} & 6.93\pmstd{0.06} & 71.13\pmstd{0.35} & 82.37\pmstd{0.20} & 79.96\pmstd{0.12} & 84.31\pmstd{0.21} & \textbf{87.43}\pmstd{0.96} & 95.96\pmstd{0.59} & 83.53\pmstd{0.07} & 99.87\%\pmstd{0.09} \\
LGS & MXFP6 & 0.9587\pmstd{0.0003} & \textbf{1.44}\pmstd{0.05} & \textbf{6.91}\pmstd{0.16} & 71.30\pmstd{0.15} & 82.19\pmstd{0.08} & 79.73\pmstd{0.23} & 84.67\pmstd{0.07} & 85.77\pmstd{0.81} & 95.83\pmstd{0.20} & 83.25\pmstd{0.11} & 99.54\%\pmstd{0.13} \\
NVFP4 & NVFP4 & 0.9450\pmstd{0.0003} & 2.45\pmstd{0.07} & 9.40\pmstd{0.18} & 71.23\pmstd{0.33} & \textbf{82.46}\pmstd{0.44} & 79.57\pmstd{0.24} & 83.86\pmstd{0.15} & 86.26\pmstd{0.83} & 95.78\pmstd{0.44} & 83.19\pmstd{0.18} & 99.47\%\pmstd{0.21} \\
MXFP4 & MXFP6 & 0.9517\pmstd{0.0004} & 2.02\pmstd{0.07} & 8.18\pmstd{0.07} & \textbf{72.18}\pmstd{0.24} & 82.28\pmstd{0.23} & 78.97\pmstd{0.24} & 84.44\pmstd{0.09} & 85.15\pmstd{0.43} & 95.45\pmstd{0.08} & 83.08\pmstd{0.14} & 99.33\%\pmstd{0.16} \\
MXFP4 & MXFP4 & 0.9048\pmstd{0.0004} & 6.98\pmstd{0.14} & 17.45\pmstd{0.03} & 69.77\pmstd{0.18} & 81.28\pmstd{0.11} & 77.92\pmstd{0.10} & 82.82\pmstd{0.26} & 85.52\pmstd{0.38} & 95.43\pmstd{0.29} & 82.12\pmstd{0.05} & 98.19\%\pmstd{0.06} \\
\midrule
\multicolumn{13}{l}{\textit{GPTQ with Hadamard rotations}} \\
MXFP6 & MXFP6 & 0.9794\pmstd{0.0001} & 0.31\pmstd{0.01} & 3.19\pmstd{0.05} & 71.34\pmstd{0.10} & 82.08\pmstd{0.30} & 79.69\pmstd{0.19} & 84.28\pmstd{0.06} & 86.14\pmstd{0.32} & 95.93\pmstd{0.34} & 83.24\pmstd{0.09} & 99.53\%\pmstd{0.11} \\
\midrule
PO2(NF4) & MXFP6 & 0.9629\pmstd{0.0003} & 1.20\pmstd{0.04} & 6.03\pmstd{0.07} & \textbf{72.02}\pmstd{0.15} & 82.15\pmstd{0.16} & \textbf{79.64}\pmstd{0.28} & \textbf{84.83}\pmstd{0.13} & \textbf{87.00}\pmstd{0.95} & 95.91\pmstd{0.13} & \textbf{83.59}\pmstd{0.16} & \textbf{99.95}\%\pmstd{0.19} \\
LGS-I & MXFP6 & 0.9644\pmstd{0.0003} & \textbf{1.10}\pmstd{0.04} & 5.65\pmstd{0.08} & 71.77\pmstd{0.18} & 82.14\pmstd{0.22} & 79.50\pmstd{0.18} & 84.60\pmstd{0.27} & 86.57\pmstd{0.59} & 95.68\pmstd{0.08} & 83.38\pmstd{0.21} & 99.69\%\pmstd{0.25} \\
PO2(Sp87) & MXFP6 & 0.9627\pmstd{0.0003} & 1.23\pmstd{0.05} & 6.22\pmstd{0.21} & 71.81\pmstd{0.20} & \textbf{82.44}\pmstd{0.14} & 79.58\pmstd{0.19} & 84.51\pmstd{0.14} & 86.20\pmstd{0.75} & 95.70\pmstd{0.19} & 83.37\pmstd{0.10} & 99.69\%\pmstd{0.11} \\
LGS-R & MXFP6 & 0.9641\pmstd{0.0002} & 1.12\pmstd{0.04} & 5.72\pmstd{0.08} & 71.56\pmstd{0.48} & 81.97\pmstd{0.16} & 79.07\pmstd{0.17} & 84.36\pmstd{0.07} & 86.63\pmstd{0.38} & \textbf{96.23}\pmstd{0.24} & 83.30\pmstd{0.07} & 99.60\%\pmstd{0.08} \\
LGS & MXFP6 & \textbf{0.9645}\pmstd{0.0003} & \textbf{1.10}\pmstd{0.04} & \textbf{5.62}\pmstd{0.02} & 71.55\pmstd{0.12} & 82.19\pmstd{0.06} & 79.18\pmstd{0.16} & 84.68\pmstd{0.34} & 86.32\pmstd{0.18} & 95.70\pmstd{0.44} & 83.27\pmstd{0.10} & 99.56\%\pmstd{0.12} \\
MXFP4 & MXFP6 & 0.9572\pmstd{0.0004} & 1.63\pmstd{0.06} & 7.03\pmstd{0.16} & 71.37\pmstd{0.35} & 82.06\pmstd{0.17} & 79.38\pmstd{0.21} & 84.32\pmstd{0.15} & 86.20\pmstd{0.83} & 96.08\pmstd{0.16} & 83.24\pmstd{0.25} & 99.52\%\pmstd{0.30} \\
MXFP4 & MXFP4 & 0.9284\pmstd{0.0004} & 4.24\pmstd{0.11} & 12.95\pmstd{0.05} & 70.77\pmstd{0.44} & 81.83\pmstd{0.00} & 78.69\pmstd{0.06} & 83.79\pmstd{0.24} & 85.71\pmstd{0.56} & 95.68\pmstd{0.35} & 82.75\pmstd{0.17} & 98.94\%\pmstd{0.21} \\
\bottomrule
\end{tabular}%
}

\vspace{1.5em}

\caption{Results on \textbf{Qwen3.5-27B} with RTN; same layout as Table~\ref{tab:app-qwen3.5-27b-gptq}.}
\label{tab:app-qwen3.5-27b-rtn}
\resizebox{\textwidth}{!}{%
\begin{tabular}{llccccccccccc}
\toprule
Method & Act. & EAR$\uparrow$ & KL$_{\mathrm{C4}}\downarrow$ & KL$_{\mathrm{W2}}\downarrow$ & LMB$\uparrow$ & PIQA$\uparrow$ & HS10$\uparrow$ & MMLU$\uparrow$ & IFE-P$\uparrow$ & GSM8K$\uparrow$ & Avg$\uparrow$ & Rec.$\uparrow$ \\
\midrule
\textit{BF16} & \textit{BF16} & \textit{1.0000} & \textit{0.00} & \textit{0.00} & \textit{71.34} & \textit{82.21} & \textit{79.60} & \textit{84.50} & \textit{88.72} & \textit{95.45} & \textit{83.64} & \textit{100.00\%} \\
\midrule
\multicolumn{13}{l}{\textit{RTN}} \\
MXFP6 & MXFP6 & 0.9718\pmstd{0.0001} & 0.58\pmstd{0.01} & 4.80\pmstd{0.03} & 71.43\pmstd{0.14} & 82.25\pmstd{0.14} & 79.83\pmstd{0.11} & 84.54\pmstd{0.15} & 86.75\pmstd{1.11} & 95.45\pmstd{0.08} & 83.38\pmstd{0.21} & 99.69\%\pmstd{0.26} \\
\midrule
LGS-R & MXFP6 & 0.9454\pmstd{0.0005} & 2.44\pmstd{0.07} & 9.64\pmstd{0.23} & 70.86\pmstd{0.24} & 82.50\pmstd{0.08} & 80.82\pmstd{0.17} & 84.55\pmstd{0.19} & \textbf{87.43}\pmstd{1.33} & 95.98\pmstd{0.08} & \textbf{83.69}\pmstd{0.21} & \textbf{100.07}\%\pmstd{0.26} \\
LGS-I & MXFP6 & 0.9458\pmstd{0.0003} & 2.41\pmstd{0.06} & 10.60\pmstd{0.09} & \textbf{71.41}\pmstd{0.14} & 82.15\pmstd{0.19} & \textbf{81.21}\pmstd{0.13} & \textbf{84.72}\pmstd{0.04} & 86.26\pmstd{1.34} & 95.63\pmstd{0.44} & 83.56\pmstd{0.26} & 99.91\%\pmstd{0.31} \\
LGS & MXFP6 & \textbf{0.9485}\pmstd{0.0000} & \textbf{2.17}\pmstd{0.03} & \textbf{8.98}\pmstd{0.18} & 70.76\pmstd{0.32} & 82.05\pmstd{0.09} & 80.62\pmstd{0.08} & 84.52\pmstd{0.13} & 87.06\pmstd{0.32} & 95.75\pmstd{0.15} & 83.46\pmstd{0.05} & 99.79\%\pmstd{0.06} \\
PO2(NF4) & MXFP6 & 0.9435\pmstd{0.0002} & 2.60\pmstd{0.05} & 10.04\pmstd{0.05} & 70.55\pmstd{0.08} & 82.28\pmstd{0.22} & 80.19\pmstd{0.18} & 84.46\pmstd{0.03} & 86.81\pmstd{0.65} & 95.22\pmstd{0.27} & 83.25\pmstd{0.07} & 99.54\%\pmstd{0.08} \\
NVFP4 & NVFP4 & 0.9391\pmstd{0.0003} & 2.97\pmstd{0.08} & 10.71\pmstd{0.01} & 70.50\pmstd{0.08} & 82.52\pmstd{0.08} & 79.83\pmstd{0.13} & 83.11\pmstd{0.14} & 86.57\pmstd{0.43} & \textbf{96.03}\pmstd{0.31} & 83.09\pmstd{0.10} & 99.35\%\pmstd{0.12} \\
MXFP4 & MXFP6 & 0.9374\pmstd{0.0002} & 3.24\pmstd{0.07} & 12.04\pmstd{0.35} & 70.79\pmstd{0.13} & \textbf{82.55}\pmstd{0.08} & 78.69\pmstd{0.09} & 83.97\pmstd{0.12} & 85.95\pmstd{0.67} & 94.82\pmstd{0.12} & 82.80\pmstd{0.19} & 99.00\%\pmstd{0.22} \\
MXFP4 & MXFP4 & 0.8968\pmstd{0.0004} & 8.25\pmstd{0.15} & 20.27\pmstd{0.12} & 68.34\pmstd{0.06} & 81.34\pmstd{0.52} & 77.58\pmstd{0.23} & 82.34\pmstd{0.15} & 85.52\pmstd{0.11} & 94.87\pmstd{0.46} & 81.66\pmstd{0.10} & 97.64\%\pmstd{0.12} \\
\midrule
\multicolumn{13}{l}{\textit{RTN with Hadamard rotations}} \\
MXFP6 & MXFP6 & 0.9763\pmstd{0.0001} & 0.42\pmstd{0.01} & 3.97\pmstd{0.03} & 71.35\pmstd{0.06} & 82.48\pmstd{0.20} & 79.56\pmstd{0.17} & 84.28\pmstd{0.06} & 87.12\pmstd{0.59} & 95.50\pmstd{0.29} & 83.38\pmstd{0.18} & 99.70\%\pmstd{0.22} \\
\midrule
PO2(NF4) & MXFP6 & 0.9466\pmstd{0.0003} & 2.38\pmstd{0.06} & 9.51\pmstd{0.05} & \textbf{71.71}\pmstd{0.16} & \textbf{82.54}\pmstd{0.20} & 79.12\pmstd{0.02} & 84.43\pmstd{0.11} & 86.14\pmstd{0.67} & 96.01\pmstd{0.12} & \textbf{83.32}\pmstd{0.16} & \textbf{99.63}\%\pmstd{0.19} \\
LGS-R & MXFP6 & 0.9486\pmstd{0.0002} & 2.17\pmstd{0.05} & 9.00\pmstd{0.04} & 69.84\pmstd{0.20} & 82.15\pmstd{0.24} & \textbf{80.47}\pmstd{0.07} & 84.68\pmstd{0.09} & 85.89\pmstd{0.47} & 95.80\pmstd{0.29} & 83.14\pmstd{0.14} & 99.41\%\pmstd{0.16} \\
LGS & MXFP6 & 0.9495\pmstd{0.0003} & 2.11\pmstd{0.05} & \textbf{8.70}\pmstd{0.01} & 70.30\pmstd{0.12} & 82.10\pmstd{0.05} & 79.68\pmstd{0.14} & \textbf{84.74}\pmstd{0.17} & 86.32\pmstd{0.18} & 95.40\pmstd{0.42} & 83.09\pmstd{0.09} & 99.35\%\pmstd{0.11} \\
LGS-I & MXFP6 & \textbf{0.9497}\pmstd{0.0003} & \textbf{2.10}\pmstd{0.05} & 8.82\pmstd{0.04} & 70.72\pmstd{0.20} & 81.88\pmstd{0.14} & 79.34\pmstd{0.13} & 83.87\pmstd{0.10} & \textbf{86.38}\pmstd{0.47} & \textbf{96.11}\pmstd{0.42} & 83.05\pmstd{0.17} & 99.30\%\pmstd{0.20} \\
PO2(Sp87) & MXFP6 & 0.9464\pmstd{0.0003} & 2.37\pmstd{0.05} & 9.70\pmstd{0.03} & 70.37\pmstd{0.10} & 82.37\pmstd{0.11} & 79.23\pmstd{0.03} & 83.88\pmstd{0.05} & 86.14\pmstd{0.49} & 95.75\pmstd{0.30} & 82.96\pmstd{0.05} & 99.19\%\pmstd{0.06} \\
MXFP4 & MXFP6 & 0.9378\pmstd{0.0003} & 3.25\pmstd{0.08} & 11.29\pmstd{0.06} & 70.26\pmstd{0.04} & 82.08\pmstd{0.03} & 79.97\pmstd{0.09} & 84.61\pmstd{0.02} & 85.58\pmstd{0.49} & 95.22\pmstd{0.08} & 82.96\pmstd{0.08} & 99.19\%\pmstd{0.10} \\
MXFP4 & MXFP4 & 0.9152\pmstd{0.0004} & 5.90\pmstd{0.14} & 16.05\pmstd{0.03} & 69.44\pmstd{0.17} & 81.74\pmstd{0.35} & 78.96\pmstd{0.13} & 83.73\pmstd{0.06} & 86.01\pmstd{1.02} & 94.95\pmstd{0.54} & 82.47\pmstd{0.15} & 98.61\%\pmstd{0.18} \\
\bottomrule
\end{tabular}%
}
\end{table*}

\end{document}